\documentclass[lettersize,journal]{IEEEtran}
\usepackage{amsmath,amsfonts,amssymb}
\usepackage{algorithmic}
\usepackage{algorithm}
\usepackage{array}
\usepackage[caption=false,font=normalsize,labelfont=sf,textfont=sf]{subfig}
\usepackage{textcomp}
\usepackage{stfloats}
\usepackage{url}
\usepackage{verbatim}
\usepackage{graphicx}
\usepackage{cite}
\usepackage{xcolor}
\newcommand{\yes}{\checkmark}
\newcommand{\half}{$\circ$}
\newcommand{\no}{$\times$}
\newcommand{\rot}[1]{\rotatebox{90}{#1}}
\newcommand{\rnn}{r_{\mathrm{nn}}}
\newtheorem{proposition}{Proposition}

\graphicspath{{figs/}}

\begin{document}
\bstctlcite{BSTcontrol}

\title{Beyond Discrete Samples: Embeddings as Geometric Lenses on High-Dimensional Data}

\author{Xinyu~Zhang and Klaus~Mueller ~\IEEEmembership{Fellow,~IEEE}
\thanks{X.~Zhang is an independent researcher (e-mail: zhang146@cs.stonybrook.edu).}
\thanks{K.~Mueller is with the Department of Computer Science, Stony Brook
University, Stony Brook, NY, USA (e-mail: mueller@cs.stonybrook.edu).}
\thanks{(Corresponding author: Xinyu Zhang.)}
}

\markboth{IEEE Transactions on Visualization and Computer Graphics}%
{Zhang \MakeLowercase{\textit{et al.}}: Embeddings as Geometric Lenses}

\maketitle

\begin{abstract}
Low-dimensional embeddings provide a view of high-dimensional data, yet their scatter plots
reveal only discrete sample positions. Even when these positions faithfully preserve sample
relationships, the geometry surrounding and connecting them remains largely unseen. We address
this geometric incompleteness by treating each embedding as a geometric lens on the data space.
By differentiating, integrating and inverting its induced out-of-sample
map, we unify the exploration of tangent spaces, paths, finite neighbourhoods and preimages. We
introduce the flow layer, a finite indicatrix: the image of a finite neighbourhood beyond its
first-order approximation, revealing nonlinear deformation and breaks of the map. Compared across embeddings of the
same data, these readings show which observations persist across lenses and which depend on the
choice of lens. We realize this framework in an interactive
visual analytics system. Case studies in single-cell lineage tracing and intensive-care data
illustrate how visually similar structures can arise from different geometric mechanisms and how
different embeddings emphasize different aspects of the same data.
Experiments on data with known geometry show what the readings capture. Across nine DR
methods, the maps range from linear to discontinuous, and the share of a neighbourhood that a
first-order reading describes spans three orders of magnitude. The
underlying operations agree with pointwise evaluation of the map at a fraction of its cost.
\end{abstract}


\section{Introduction}\label{sec:intro}

Low-dimensional embeddings are central to the visual exploration of high-dimensional data. From
single-cell profiles to patient records and image features, analysts use embeddings to identify
populations, interpret relationships between samples and investigate the structure of the data
space. Yet much of what they seek to understand lies beyond the projected samples themselves.

Two distinct problems separate an embedding plot from the data it represents. The first is
\emph{geometric distortion}: the geometry of the data changes under the mapping. It has been
studied extensively through stress, trustworthiness, continuity and neighbourhood
preservation~\cite{kaski2003trustworthiness,chen2009lcmc,nonato2019projection,jeon2025backstage}.
The second is \emph{geometric incompleteness}: the scatter plot shows discrete sample positions but
leaves the geometry surrounding and connecting them largely unseen. Even an embedding that
preserved every distance between samples would not reveal how the space between them is rendered,
how a neighbourhood responds to feature variation, or what data an unsampled position stands for.
Distortion is a problem of the mapping; incompleteness is a problem of the representation.

\begin{figure*}[!t]
\centering
\includegraphics[width=\textwidth]{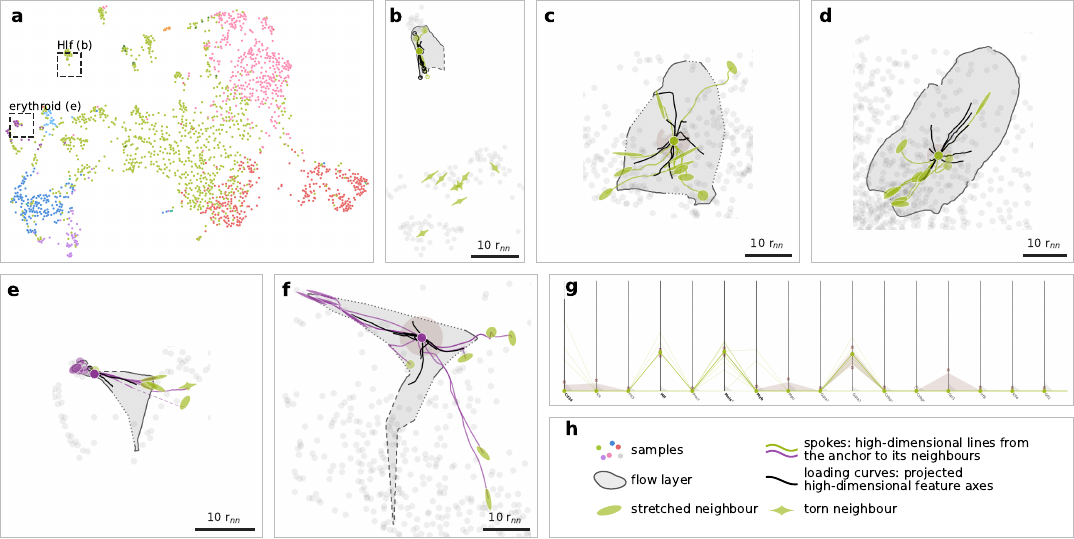}
\caption{Two islands of undifferentiated cells on UMAP (LARRY). (a) UMAP overview. (b) Cell 272 of
the Hlf island through the UMAP lens: tear glyphs at the eight high-D neighbours outside the island,
loading curves, spokes cut before they arrive (hollow ends), and a truncated flow layer. (c, d) The
same query under PHATE and MDS: all spokes arrive and the flow layers are not cut. (e, f) Cell 621
on the erythroid island under UMAP and PHATE: as isolated on UMAP, but all spokes arrive. (g) The
PCP of 272 and its neighbours, with the band of trusted preimages at the anchor. (h) Key.}
\label{fig:teaser}
\end{figure*}

The distinction has practical consequences. Consider two apparently isolated populations in the
UMAP embedding of single-cell lineage data in Fig.~\ref{fig:teaser}. Their visual separation
suggests similar relationships to the surrounding populations. Yet one is separated by a break of
the map, while the other lies within a continuously stretched neighbourhood; the scatter plot alone
does not distinguish the two. Followed back into the data, the first island turns out to form where
a single rare marker was detected, which points further investigation at marker detection rather
than at a new cell subtype. Understanding such structures requires access not only to where
samples lie, but to how the mapping renders the space around and between them.

This perspective distinguishes three geometries: the \emph{data geometry} in the original space,
the \emph{observed geometry} of the projected samples, and the \emph{induced geometry} that
connects them through the mapping. In the terms of a lens, the data geometry is the object, the
observed geometry its image at the samples, and the induced geometry the lens itself. We make the
induced geometry accessible to visual exploration.

Our framework builds on the map of an embedding, its out-of-sample map~\cite{liu2025loomap}, which
is defined for DR methods with an objective, including the non-parametric t-SNE, UMAP and PHATE,
without refitting the embedding. Prior work has explored its infinitesimal behaviour through
differentiation~\cite{bian2021implicit} and its behaviour along paths through
integration~\cite{zhang2026paperA}. We bring these readings into one framework and extend them to
finite neighbourhoods. Differentiation shows how local variations of the data are rendered;
integration follows the map along curves; and mapping finite regions shows how whole
neighbourhood slices are rendered beyond their first-order approximation. For this last level we
introduce the \emph{flow layer}, a finite indicatrix whose infinitesimal limit is the classical
distortion ellipse. The two differ because the maps of DR methods differ in \emph{regularity}, and
with it in their \emph{linearization radius}, the share of a neighbourhood that a first-order
reading describes: it spans three orders of magnitude across common methods.
Inverse probes complement these forward readings by relating positions on the plane back to the
data space.

An embedding thus acts as a \emph{geometric lens} on the data: the samples are what it shows, and
these readings show how it shows them. Different embeddings are different lenses on the same data,
so reading several of them side by side gives complementary perspectives: observations that
persist across lenses gain support, while those that change reveal their dependence on the lens.

We realize this framework in an interactive visual analytics system and examine it through a
usage scenario, two case studies and a geometric and computational evaluation
(Sections~\ref{sec:scenario}--\ref{sec:quant}).

Our contributions are:
\begin{itemize}
\item \textbf{C1, a unified geometric framework for high-dimensional data exploration}, organizing
differential, integral and inverse readings of embeddings around their induced maps
(Section~\ref{sec:framework}).
\item \textbf{C2, flow layers for finite neighbourhood geometry}, extending the 
distortion ellipse beyond its infinitesimal regime to reveal the shape, nonlinearity and
continuity of neighbourhood mappings (Section~\ref{sec:flowlayer}), and comparing nine DR
methods by the regularity of their maps (Section~\ref{sec:regions}).
\item \textbf{C3, interactive geometric exploration across embeddings}, integrating complementary
geometric readings and data-space interactions within a visual analytics system
(Section~\ref{sec:system}).
\item \textbf{C4, case studies} in single-cell lineage tracing and
intensive-care data, showing what the geometric readings reveal beyond the scatter plot
(Section~\ref{sec:cases}).
\end{itemize}

\section{Related Work}\label{sec:related}

\subsection{Distortion and Reliability of Embeddings}\label{sec:rw-distortion}
To understand the data through an embedding, one must first understand how the embedding
transforms the data; distances, cluster sizes and gaps in t-SNE and UMAP plots are known to
mislead~\cite{wattenberg2016tsne,chari2023specious}. Trustworthiness and
continuity~\cite{kaski2003trustworthiness} and the local continuity
meta-criterion~\cite{chen2009lcmc} count neighbours lost or gained, per sample in their local
versions; Nonato and Aupetit~\cite{nonato2019projection} relate such distortions to analysis
tasks, and Jeon et al.~\cite{jeon2025backstage} survey reliability problems in DR-based visual
analytics. Distortion visualizations draw these values on the plot, from maps of stretching and
compression~\cite{aupetit2007distortions} to ellipse
glyphs~\cite{raval2024hypertrix,sankaran2026distortions}, and Probing
Projections~\cite{stahnke2016probing} makes them explorable around a selected sample.
These works characterize the mapping at the samples.

\subsection{Geometry Beyond Discrete Samples}\label{sec:rw-beyond}
A scatter plot shows one geometric object, the position of each sample. Prior work adds further
objects, which we order by the levels of Table~\ref{tab:framework}.
\emph{Tangent space:} Besides ellipse glyphs, many methods relate the local layout to the original
dimensions: by estimating from the data which dimensions explain, vary along or span a
neighbourhood~\cite{tian2021multiple,pagliosa2016variability,fujiwara2020ccpca,sohns2022attribute},
by fitting surrogates~\cite{bibal2020lime,marcilio2021shapley,meneses2026fadex}, or by
differentiating the method itself. DimReader~\cite{faust2019dimreader} propagates perturbations of
a variable through the optimization, Corbugy et
al.~\cite{corbugy2024gradient,corbugy2024insightsne} and Zabel et al.~\cite{zabel2026stability}
differentiate t-SNE, and Bian et al.~\cite{bian2021implicit} differentiate the DR objective
implicitly to draw local subspaces as glyphs.
\emph{Curves:} Prolines~\cite{cavallo2018praxis} trace an attribute over its range for PCA and
autoencoders; Zhang and Mueller~\cite{zhang2026paperA} integrate the induced velocity field of a
non-parametric method along a high-dimensional path.
\emph{Unsampled positions:} LOO-map~\cite{liu2025loomap} defines the out-of-sample map with the
embedding frozen, the induced map, and derives from it per-sample perturbation and singularity scores and the discontinuities of the map; Zhang and
Mueller draw the induced velocity of one data direction over the whole plane as a flow field.
\emph{Finite regions:} The infinitesimal behaviour of a map does not determine its behaviour over
a finite region: beyond first order, the map can bend a neighbourhood away from its local space, leave
neighbours outside the image it reaches, or tear it. LOO-map's perturbation score probes a finite
scale but reduces it to one number per sample, and a flow field shows one direction at a time.
None of these works represents the image of a finite neighbourhood, which the flow layer provides.

\subsection{Interacting With the Data Space}\label{sec:rw-interact}
Other systems let the analyst act on the data space, a form of data manipulation in the taxonomy
of Sacha et al.~\cite{sacha2017interaction}. To ask what happens when a feature changes,
iPCA~\cite{jeong2009ipca} recomputes PCA after an edit in any coordinated view,
Praxis~\cite{cavallo2018praxis} projects feature edits forward, and GapMiner~\cite{zhang2025void}
moves a sample on parallel coordinates along the loadings of a PCA map to
explore empty regions of the data; our system adopts this editing interaction. To ask what data a
position stands for, inverse projection interpolates from the
samples~\cite{amorim2015rbf,stahnke2016probing}, learns an
inverse~\cite{espadoto2019nninv,espadoto2023unprojection} or, in Praxis, projects backward to
feature values; dense maps extend the inverse to the whole
plane~\cite{rodrigues2018decision,espadoto2023unprojection}, and Zhang and Mueller carry a path
drawn on the plane back to the data space, without an interface. For non-parametric methods such as t-SNE, UMAP and PHATE, none of
these systems moves a sample under the method's own objective or returns a preimage that the
method itself maps to the requested position.

\subsection{Positioning}\label{sec:rw-compare}
Matrix visualizations~\cite{cutura2020matrix} contrast DR
algorithms and their parameters, the Embedding Comparator~\cite{boggust2022comparator} and
embComp~\cite{heimerl2022embcomp} compare sample neighbourhoods across embeddings, and DimReader
and FADEx compare their local readings across methods. These comparisons operate on the samples;
comparing what methods do to the same neighbourhood, path or preimage first requires these objects
to be defined for each method.
Table~\ref{tab:related} compares the closest techniques and systems by the geometric levels they
address and by how they reach them.

\begin{table}[!t]
\caption{Capabilities by geometric level. \yes: yes; \half: partly; \no: no; --: not applicable.}
\label{tab:related}
\centering
\scriptsize
\setlength{\tabcolsep}{1.6pt}
\begin{tabular}{l*{12}{c}}
\hline
 & \rot{iPCA~\cite{jeong2009ipca}} & \rot{Probing~\cite{stahnke2016probing}}
 & \rot{Praxis~\cite{cavallo2018praxis}} & \rot{GapMiner~\cite{zhang2025void}}
 & \rot{distortions~\cite{sankaran2026distortions}}
 & \rot{LOO-map~\cite{liu2025loomap}} & \rot{DimReader~\cite{faust2019dimreader}}
 & \rot{Bian~\cite{bian2021implicit}}
 & \rot{Corbugy~\cite{corbugy2024gradient}}
 & \rot{FADEx~\cite{meneses2026fadex}} & \rot{Zhang~\cite{zhang2026paperA}}
 & \rot{\textbf{Ours}} \\
\hline
Point distortion & \no & \yes & \no & \no & \yes & \yes & \no & \yes & \no & \yes & \yes & \yes \\
Tangent response & \yes & \no & \no & \yes & \no & \no & \yes & \half & \yes & \yes & \yes & \yes \\
Finite paths & \no & \no & \yes & \half & \no & \half & \no & \no & \no & \no & \yes & \yes \\
Finite region & \half & \no & \no & \no & \no & \no & \no & \no & \no & \no & \no & \yes \\
Forward edit & \yes & \no & \yes & \yes & \no & \no & \no & \no & \no & \no & \half & \yes \\
Inverse & \yes & \half & \yes & \no & \no & \no & \no & \no & \no & \no & \yes & \yes \\
\hline
Non-param.\ DR & \no & \yes & \no & \no & \yes & \yes & \yes & \yes & \yes & \yes & \yes & \yes \\
Exact derivatives & -- & -- & -- & -- & \no & \half & \yes & \yes & \yes & \no & \yes & \yes \\
Multi-embedding & \no & \no & \no & \no & \yes & \half & \yes & \half & \no & \half & \half & \yes \\
Interactive & \yes & \yes & \yes & \yes & \yes & \no & \no & \yes & \no & \no & \no & \yes \\
\hline
\end{tabular}
\end{table}

\section{Background}\label{sec:background}
Let $X=\{x_i\}\subset\mathbb{R}^D$ be the data and $Y=\{y_i\}\subset\mathbb{R}^2$ the fitted
embedding, and let $e_1,\dots,e_D$ be the standard basis of $\mathbb{R}^D$, one axis per feature.
For a DR method with objective $L(Y;X)$ we write the conditional objective of one
extra point $P\in\mathbb{R}^D$ placed at $y\in\mathbb{R}^2$ as $f(P,y)$, with $X$ and $Y$ held
fixed. Following LOO-map~\cite{liu2025loomap}, the induced map is
\begin{equation}
y^*(P)=\arg\min_y f(P,y).
\end{equation}
We call $y^*$ the \emph{map of the embedding}: for neighbour embeddings it approximates running
the method again with $P$ added and returns the samples to their positions, $y^*(x_i)\approx y_i$~\cite{liu2025loomap}, and for methods with an out-of-sample
extension it is that extension (Table~\ref{tab:methods}). The fitted embedding is this map at the
samples, and the \emph{regularity} of the map, linear, smooth, piecewise smooth or discontinuous,
is a property that the point set does not have.

On a regular branch of minimizers, where $H_{yy}=\nabla^2_{yy}f$ is positive definite at $y^*$,
implicit differentiation of the stationarity condition $\nabla_y f(P,y^*)=0$ gives the
Jacobian~\cite{bian2021implicit}
\begin{equation}
J(P)=\frac{\partial y^*}{\partial P}=-H_{yy}^{-1}H_{yP},\qquad H_{yP}=\nabla^2_{yP}f,
\end{equation}
computed exactly by automatic differentiation. $J$ carries an infinitesimal variation of the data
to the plane. Zhang and Mueller~\cite{zhang2026paperA} extend it to finite variations: a path
$P(t)$ induces the velocity $\dot y=J(P(t))\dot P(t)$, and integrating it carries the whole path
onto the plane, as a numerical realization of $y^*$ along the path. These relations hold along a
regular branch; the branch ends where $H_{yy}$ becomes singular or where the minimizer passes to
another basin of the objective.

\section{Reading an Embedding as a Geometric Lens}\label{sec:framework}

A scatter plot shows the induced map only at the samples. Once the map can be evaluated,
differentiated and followed, we can show the image $y^*(\mathcal{S})$ of any set $\mathcal{S}$ in
the data space: a small set gives the tangent-space response, a curve gives spokes, loading curves
and paths, and a finite region gives the flow layer (Table~\ref{tab:framework}). The lens can
also be read backward, from a position on the plane to the data that produce it, and across
embeddings, viewing the same query through several of them. Since no embedding is a neutral
observer, the framework shows both the geometry seen through the lens and the limits of the lens
itself. For an explicit map, $y^*$ denotes its out-of-sample extension.

\begin{table*}[!t]
\caption{Geometric Levels and Directions of the Induced Map $y^*(P)$\label{tab:framework}}
\centering
\begin{tabular}{|p{0.11\textwidth}|p{0.3\textwidth}|p{0.25\textwidth}|p{0.22\textwidth}|}
\hline
Level & Construction & What it shows & Related established reading\\
\hline
Point & $y^*(x_i)=y_i$ & where the sample lands & the scatter plot\\
\hline
Tangent space & $J(x_i)U_i$, $U_i$ a local tangent basis; columns $J(x_i)e_j$ & distortion
ellipse; first-order feature response & local distortion; gradient attribution (equal by
definition)\\
\hline
Curves & spokes: $y^*$ along graph paths to the $k$ neighbours; loading curves:
$y^*(x_i+s e_j)$; paths: $y^*$ along a high-D path to another sample & continuity of the map
toward each neighbour; finite feature response; continuity between two samples & missing
neighbours, continuity (per-pair counterpart); prolines\\
\hline
Finite region & flow layer $\mathcal{F}_i(r)=y^*(\mathcal{D}_i^{\mathrm{valid}}(r))$ & radial
consistency, shape, nonlinearity, continuity & none; its first-order limit is the distortion ellipse\\
\hline\hline
Inverse & preimage $x^*$ with $y^*(x^*)=y$; inverse region; drag with band & what data a
position stands for & inverse projection, with the method's own map\\
\hline
\end{tabular}
\end{table*}

\subsection{Infinitesimal Geometry}
A projected point shows where a sample lands; $J(x_i)$ carries
every small variation of the sample to the plane. The \emph{tangent
directions} are those in which the data vary locally: a
$d$-dimensional basis $U_i\in\mathbb{R}^{D\times d}$ is estimated from the neighbours of $x_i$,
and $J(x_i)U_i$ maps this tangent space to the plane. Its singular vectors give the distortion
(Tissot) ellipse, and its two leading right singular vectors span the \emph{principal response
plane}, the tangent directions the map renders most strongly. The \emph{feature directions} are edits of one original dimension: the column
$J(x_i)e_j$ is the first-order displacement of the sample when feature $j$ changes alone, a
gradient attribution of the layout to the original dimensions. Unlike a tangent direction, such
an edit can leave the data.

\subsection{Curves and Regions}
At finite distances we follow the map along a path $\gamma$ in the data space. 
The curves of the system differ only in the choice of $\gamma$, and each
is followed until it is \emph{truncated} by the checks of Section~\ref{sec:maps}, which every
finite product of the system passes through.

A \emph{spoke} takes $\gamma$ from the anchor to one of its $k$ high-D neighbours along a path on
the neighbourhood graph. A neighbour whose Euclidean proximity is not supported by the local tangent space is classed as a
\emph{short circuit} and not walked. Where trustworthiness and continuity count how many
neighbours are kept or lost, spokes state for each pair whether the map is continuous between the
two samples, and where it breaks.

A \emph{loading curve} takes $\gamma(s)=x_i+s e_j$ over a finite range of $s$, bounded by three
standard deviations and by the observed range of the feature, and extends the column $J e_j$ to
finite edits. A \emph{path} takes $\gamma$ from the anchor to another sample through the data
space and shows whether the map is continuous between the two, and where it tears.
A neighbourhood contains a continuum of such curves.

\subsection{Inverse Exploration}
Analysis often starts on the plane, at a position or an empty area. Since $D>2$ the map is
many-to-one, so a probe has to choose one preimage. The inverse at a position $y$ is a
preimage $x^*$ with $y^*(x^*)=y$, computed by continuation from the anchor within the local tangent space of the data
(Appendix~\ref{app:impl}). $x^*$ is therefore a least-change preimage relative to the anchor along
the local directions of the data. The
\emph{inverse region} collects the positions around the anchor where such a preimage is found and
passes the trust checks. Along a path on the plane, the preimage is continued from point to point,
and the \emph{band} at a position is the per-feature range of trusted preimages there. These probes read positions between samples back into the data space with the method's
own mapping mechanism, free from a learnable inverse model.

\subsection{Computational Realization}\label{sec:maps}
The framework needs only a map that can be evaluated, differentiated and followed; how the map
is defined decides how the system computes it. MDS~\cite{borg2005mds},
t-SNE~\cite{vandermaaten2008tsne}, UMAP~\cite{mcinnes2018umap} and PHATE~\cite{moon2019phate}
define their out-of-sample map implicitly, as the minimizer of an objective; we call these
\emph{implicit} maps and follow them by integration shown in
Section~\ref{sec:background}. Isomap~\cite{tenenbaum2000isomap} and
LLE~\cite{roweis2000lle} come with out-of-sample extensions of their own, and PCA, Laplacian
eigenmaps~\cite{belkin2003laplacian} and diffusion maps~\cite{coifman2006diffusion} with
closed-form ones; we call these \emph{explicit} maps and evaluate them directly, point by
point. An explicit map has no path
dependence, but it can still jump, for instance where the neighbour set used by the extension
switches.

A path is checked at every step. It is truncated at a \emph{jump} where its position moves far
relative to its own recent step length, and at a \emph{branch} where the minimizer re-solved from
the current position fails a branch check; Appendix~\ref{app:impl} gives the criteria. All
lengths on the plane are measured in $\rnn$, the median nearest-neighbour distance of the
embedding.

\section{The Flow Layer: A Finite Neighbourhood Through the Lens}\label{sec:flowlayer}

A curve shows the map along one direction, but a neighbourhood extends in many. The flow layer
follows a fan of curves from the anchor and shows the image of the finite neighbourhood they span.
It is a \emph{finite indicatrix}: where an indicatrix~\cite{raval2024hypertrix} is the image
of an infinitesimal circle and reduces to the distortion ellipse, the flow layer is the image of a
circle the size of the neighbourhood and shows what the ellipse misses.

\subsection{Definition}
Let $E_i\in\mathbb{R}^{d\times2}$ hold the two right singular vectors of $J(x_i)U_i$ that span the
principal response plane. Since $J(x_i)U_i$ has rank at most two, this plane carries its whole first-order
response. Directions orthogonal to it move the image only from second order on, and the system lets
either axis of the plane be replaced by one of them. For each angle $\theta$, let $\gamma_\theta(s)$ be the curve that starts
at $x_i$ in the direction $U_iE_i(\cos\theta,\sin\theta)^\top$ and is walked along the data: at
each step the direction is projected onto the tangent space estimated at the current position,
and $s$ accumulates only the tangential part of each step. The \emph{local disc} of radius $r$ is
\begin{equation}
\mathcal{D}_i(r)=\{\gamma_\theta(s):\ \theta\in[0,2\pi),\ 0\le s\le r\},
\end{equation}
an approximation to the geodesic disc of the data in the principal response plane. We take $r=r_k$,
the tangent projection length of the farthest neighbour that is not a short circuit. Each ray
$\gamma_\theta$ is carried through the induced map until it is truncated; the part reached before
truncation forms the \emph{valid domain} $\mathcal{D}_i^{\mathrm{valid}}(r)$, and the \emph{flow
layer} is
\begin{equation}
\mathcal{F}_i(r)=y^*\bigl(\mathcal{D}_i^{\mathrm{valid}}(r)\bigr).
\end{equation}
$\mathcal{D}_i(r)$ is what we examine and $\mathcal{F}_i(r)$ how the map renders it: the flow
layer is the data neighbourhood as the map shows it.

\subsection{From Differential to Finite Geometry}
\begin{proposition}
Let $y^*$ be continuously differentiable near $x_i$, let the rays satisfy
$\gamma_\theta(s)=x_i+sU_iE_iu_\theta+O(s^2)$ uniformly in $\theta$, with
$u_\theta=(\cos\theta,\sin\theta)^\top$, and let no ray be truncated for $s\le r$ when $r$ is small,
so that $\mathcal{D}_i^{\mathrm{valid}}(r)=\mathcal{D}_i(r)$. Then, in the Hausdorff distance between
compact sets of the plane,
\begin{equation}
\lim_{r\to0}\frac{1}{r}\bigl(\mathcal{F}_i(r)-y_i\bigr)=J(x_i)U_iE_i\,B_1=J(x_i)U_i\,B^d_1,
\end{equation}
where $B_1$ and $B^d_1$ are the closed unit discs in $\mathbb{R}^2$ and $\mathbb{R}^d$: the flow
layer, rescaled by its radius, converges to the filled distortion ellipse of the map at $x_i$.
\end{proposition}
The proof, a first-order expansion of $y^*$ along each ray, is given in
Appendix~\ref{app:proof}.

The flow layer thus
contains the static glyph of Bian et al.\ as its first-order limit; at finite radius it shows what
that limit misses: nonlinear deformation of the neighbourhood, and truncation.

\emph{Linearization radius.} How far the limit holds depends on the regularity of the map. On
the straight line $P_\theta(s)=x_i+sU_iE_iu_\theta$, let $\delta_\theta(s)$ be the distance of
$y^*(P_\theta(s))$ from its first-order prediction $y_i+sJ(x_i)U_iE_iu_\theta$, relative to the
length of the predicted displacement. The \emph{linearization radius} $\rho_i$ is the median over
directions of the largest $s/r$ up to which $\delta_\theta\le0.1$: the share of the neighbourhood
that the ellipse, and any reading taken from $J(x_i)$, describes. The prediction fails for one of
two reasons. The image of a line changes continuously, at a rate of which $J(x_i)$ is the value at
the anchor, and by jumps, where the minimizer or the form of the map changes; either the rate
changes along the line, as on a curved map, or part of the change is carried by jumps, which no
derivative records.

\subsection{Reading a Flow Layer}
\begin{figure*}[!t]
\centering
\includegraphics[width=\textwidth]{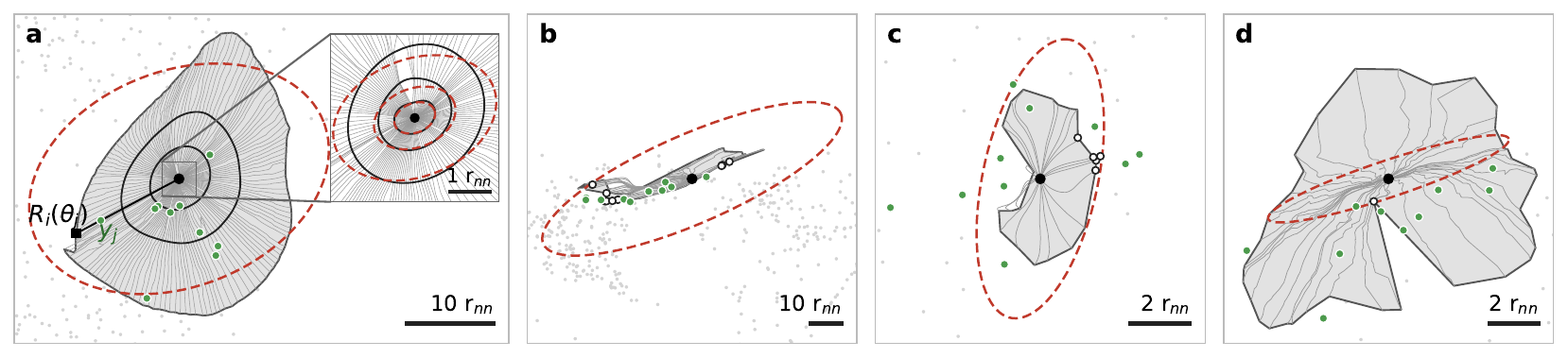}
\caption{Flow layers of pendigits sample 109, each at its own scale. (a) MDS: rays, outlines at $r/4$, $r/2$
and $r$, the distortion ellipse scaled to $r$ (dashed), the ten neighbours, and the reach $R_i(\theta_j)$ toward
neighbour $j$; inset: outlines at $r/36$, $r/18$ and $r/9$ against their ellipses. (b) PHATE, (c) t-SNE, (d) UMAP;
hollow ends mark truncated rays. Each method samples its own principal response plane.}
\label{fig:flowlayers}
\end{figure*}

We read a flow layer against the anchor's own neighbours and their positions in the same
embedding. Each of the four readings answers one
question and describes a different object.
Figure~\ref{fig:flowlayers} shows the construction on one pendigits sample and its flow layers under four
embeddings.

\emph{Radial consistency.} For each neighbour $j$ we compare where it lands with where the flow
layer reaches in the same direction:
\begin{equation}
q_j=\frac{\|y_j-y_i\|/R_i(\theta_j)}{\|E_i^\top U_i^\top(x_j-x_i)\|/r_k},
\end{equation}
where $R_i(\theta_j)$ is the radius of the flow layer in the direction of $y_j-y_i$ and $E_i$ spans the principal response plane. $q_j=1$
means the neighbour lands where the flow layer, extended in proportion, would reach; $q_j>1$ means
it is placed farther out, relative to the reach of the flow layer, than its place in the data
neighbourhood, $q_j<1$ farther in. A region's radial consistency is the median of $q_j$. The quantity is invariant to a uniform
scaling of the embedding.

\emph{Shape.} The convexity deficit $1-A/A_{\mathrm{hull}}$ of the outline, and the ratio of its
principal axes.

\emph{Nonlinearity.} How far the map departs from its linearization at the anchor over the region:
\begin{equation}
N_i=\frac{\operatorname{mean}_P\|y^*(P)-y_i-J(x_i)(P-x_i)\|^2}
{\operatorname{mean}_P\|J(x_i)(P-x_i)\|^2},
\end{equation}
over the sampled points $P$ on the valid rays (Appendix~\ref{app:protocols}). $N$ compares each image point with the linear prediction at the data point the ray actually reached, so it
isolates the nonlinearity of the map; the visible gap between a flow layer and its ellipse also contains the bending of
the rays along the data, which carries them out of the tangent plane at the anchor. A high axis ratio with low $N$ is
linear anisotropy; a high $N$ is deformation beyond the reach of $J$.

\emph{Continuity.} The fraction of outline vertices whose ray was truncated, i.e.\ the share
of directions in which the map could not be followed reliably to radius $r$. For an implicit map a truncation points to a singularity or a branch
transition on the ray, where transport becomes path-dependent~\cite{zhang2026paperA}; for an
explicit map, single-valued by construction, it is a jump of the extension, for LLE where its
neighbour set switches.

\section{Interactive Exploration Through Geometric Lenses}\label{sec:system}

In the visual analytics system, an investigation starts from an observation on the plot, inspects
the geometry around it, probes the data between and beyond the samples, compares the reading
across embeddings, and returns to the data to check it, in any order; the LARRY case
(Section~\ref{sec:cases}) follows these steps.

\subsection{Analytical Tasks}\label{sec:tasks}
The tasks follow from the question of this paper, what an embedding shows of the data around and
between its samples, from the literature of Section~\ref{sec:related}, and from our exploration of
the datasets in Sections~\ref{sec:scenario} and~\ref{sec:cases}.
\begin{itemize}
\item[T1] \emph{Characterize the neighbourhood of a sample}: what the data look like around it, and
whether its neighbours sit where the map's continuous image of the neighbourhood reaches (flow
layer, spokes, local variance).
\item[T2] \emph{Interpret feature variation}: which original features vary in the local structure,
and how the map renders them over a finite range (loading curves, PCP).
\item[T3] \emph{Relate two samples}: how the data change from one sample toward another, and
whether the map follows that change continuously (paths).
\item[T4] \emph{Explore unsampled configurations}: where an edited sample lands, and what data a
position between samples stands for (PCP edits, reanchoring, inverse).
\item[T5] \emph{Assess dependence on the embedding}: which readings of T1--T4 persist when the
embedding changes (cross-method glyph, method switch).
\end{itemize}

\subsection{Overview and Design Rationale}
\begin{figure*}[!t]
\centering
\includegraphics[width=\textwidth]{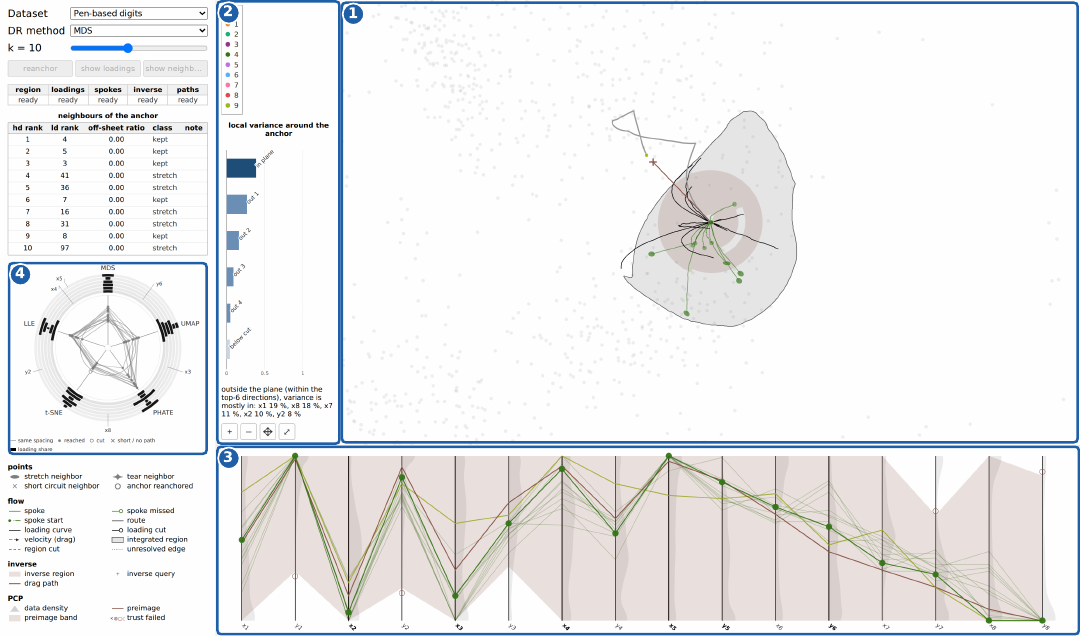}
\caption{The visual analytics system at pendigits anchor 109 on MDS, after the drag toward 231 of
Section~\ref{sec:scenario}. Each framed view answers one question: (1) the scatter view, how is
this neighbourhood rendered (flow layer, spokes, loading curves, inverse region, the path from 109
to 231 and the drag); (2) the
strip with the local variance chart, how much of the local variation the flow layer covers; (3) the PCP,
what data could lie here (anchor, neighbours, preimage $x^*$ and its band); (4) the cross-method
glyph, does this persist across embeddings. Left: controls, phase table, neighbour table and
legend.}
\label{fig:overview}
\end{figure*}

The views take three roles (Figure~\ref{fig:overview}). The scatter view shows the geometry the current embedding renders:
clicking a sample makes it the \emph{anchor}, and the system computes its readings in
phases---Jacobian, spokes, loading curves, flow layer, inverse region. A strip beside it holds the local variance chart, 
the class legend and scented widgets.
The PCP shows the data space; it is linked to the scatter view by sample and class colour, and
through the induced map in both directions (Section~\ref{sec:bidir}). A side panel holds the
neighbour table and the cross-method glyph, which compares the anchor across embeddings
(Section~\ref{sec:glyph}). A slider sets the number of neighbours $k$ in consideration. 
Three principles run through all views.

\emph{D1, one meaning per colour.} Black marks axes and attributes (PCP axes, loading curves,
loading shares); grey marks relations between samples (the flow layer, the neighbour contours of
the glyph); class colours mark samples and spokes; red-brown marks everything that belongs to the
inverse (the inverse region, the query position, the drag route, the preimage and its band).

\emph{D2, geometry on the plot.} Spokes, loading curves and the flow layer are drawn over the
scatter plot, so the analyst keeps the mental map of the embedding.

\emph{D3, reliability in view.} No curve, spoke or region is extrapolated past a truncation, and
every truncation keeps a visible carrier: a loading curve ends in a hollow circle at its cut, a
flow-layer edge that touches a truncated vertex is dashed, and an unreached spoke ends in a hollow
circle; short circuits are marked in the neighbour table.

\subsection{One Point: From Region to Features}
\emph{Flow layer and spokes.} The flow layer is drawn as a grey area and the spokes in the class
colour of the anchor; read together, they separate a stretch from a break
(Section~\ref{sec:glyph}). A neighbour that is lost
is drawn with its own first-order glyph: a distortion ellipse when the map stretches the pair, a
concave diamond when it tears it, and a cross when it is a short circuit, close to the anchor in
the data space but only through a shortcut across the data. The glyph keeps a fixed area. Only 
its orientation, the direction in which the map stretches the neighbour's own neighbourhood most, 
and its aspect ratio, how anisotropic that stretch is, are read.

\emph{Loadings and PCP.} The loading curves of the features with the largest $\|Je_j\|$ are drawn
from the anchor, six by default; clicking a PCP axis adds or removes its curve. With an
anchor selected, the PCP draws the anchor and its neighbours, with a one-dimensional density
beside each axis, so a direction seen on the plot can be checked against the feature values of the
samples.

\emph{Local variance.} The flow layer samples one plane of the tangent space; the local variance
chart shows how much of the local variation that plane holds. It splits the variance of the data
around the anchor, from a local PCA, into the share in the principal response plane, the share of
each tangent direction outside it, and the share below the variance cut; a bar below the noise
floor is grey and labelled as noise. A line under the chart names the features that carry the variance outside the plane.

\subsection{Paths Between Samples}
Clicking a non-neighbour sample requests the path from the anchor to it.
Breaks are drawn on the path, segments where the neighbour set of the extension switches are drawn
dashed, and the PCP highlights the end sample as well.

\subsection{Back to the Data Space}\label{sec:bidir}
The PCP and the scatter view are linked through the map in both directions. \emph{Forward},
dragging a handle on a PCP axis edits one feature of the anchor, and the edited point moves on the
scatter view along the loading curve of that feature, off the samples. While a handle is held, the
first-order velocity $J\hat v$ is drawn at the dragged point; past the cut of the loading curve, a
label says so. \emph{Reanchoring} makes the edited point the centre of further exploration: the
\emph{reanchor} button solves $y^*$ there, and the \emph{show loadings} and \emph{show neighbours}
buttons draw the loading curves, spokes and flow layer around it. The edited point is thus read
through the lens like any sample. An anchor is not bound to any samples.

\emph{Inverse}, clicking the selected anchor again inverts the map there and draws the band of
trusted preimages on the PCP. Dragging from the anchor across the scatter view inverts the map
along the drag: the preimage $x^*$ follows the pointer on the PCP as a red-brown polyline, and on
release the PCP shows the band at the final position and the scatter view shows the inverse region
in light red-brown.

\subsection{Comparing Lenses at One Anchor}\label{sec:glyph}
Switching the method repeats the readings one embedding at a time. To compare embeddings at
once, the side panel draws a radar glyph with rings for the
anchor (Figure~\ref{fig:radar_larry}), with one axis per method. The anchor's $k$ high-D neighbours
are the same under every method, so each neighbour $j$ is drawn as one grey contour across the
axes. Its value on the axis of method $m$ is the \emph{placement ratio}
\begin{equation}
s_j^m=\frac{\|y_j^m-y_i^m\|/\bar d_k^m}{\|x_j-x_i\|/\bar d_k^{\mathrm{high}}},
\end{equation}
where $\bar d_k^m$ is the median, over all samples, of the distance to the $k$-th nearest neighbour in
embedding $m$, and $\bar d_k^{\mathrm{high}}$ the same quantity in the data. $s_j^m$ does not
change when an embedding is scaled, and $s_j^m=1$, drawn as a baseline circle, means that the
neighbour is placed as far from the anchor, relative to a typical $k$-th neighbour, as in the data.
The placement ratio compares a
neighbour with the data, the radial consistency $q$ of Section~\ref{sec:flowlayer} compares it with
the flow layer; together they separate a stretch from a break. A neighbour placed far out whose
spoke arrives and whose $q$ is near one is carried there by the continuous map; one placed far out
with a cut spoke is separated by a break, and its contour is interrupted on both sides of that
axis.

Around the contours, one ring per feature shows the \emph{loading share}
$\|Je_j\|/\sum_l\|Je_l\|$ of each method at the anchor, the share of the map's first-order response
to unit edits of that feature, as a black arc on that
method's axis. A ring with arcs on every axis marks a feature that all embeddings stretch at the
anchor; an arc on one axis only marks a feature that one embedding alone stretches.
Appendix~\ref{app:impl} gives the drawing conventions.

\section{Usage Scenario: One Digit Through Five Lenses}\label{sec:scenario}

Pendigits records handwritten digits as eight pen positions resampled along each stroke; we name
the features $x_1,y_1,\ldots,x_8,y_8$, each between 0 and 100. An analyst who knows the scatter
plot of this dataset well asks what lies between a 4 and a 9 that sit close together on it.

On MDS the analyst clicks sample 109, a digit 4. Every spoke reaches its neighbour and the flow
layer is not cut; five of the ten neighbours are stretched to plane ranks 16 to 97, but the flow
layer reaches them, so they are carried there by a stretch. The principal response plane carries
39\% of the local variance; the local variance chart places the rest mostly in $x_1$, $x_8$ and
$x_7$, the start and the end of the stroke.

\begin{figure*}[!t]
\centering
\includegraphics[width=\textwidth]{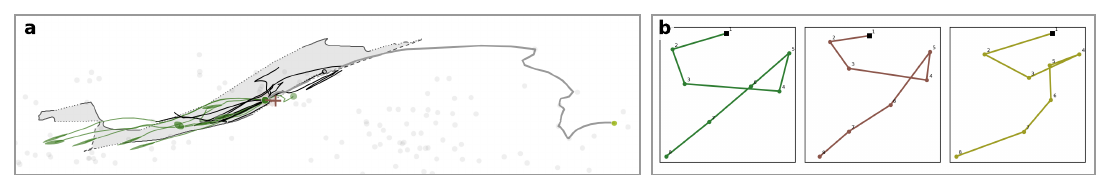}
\caption{Pendigits anchor 109 and the nearest 9 in the data, sample 231; the same query on MDS is
shown in Figure~\ref{fig:overview}. (a) On PHATE, the anchor with its spokes, flow layer and loading
curves, the path from 109 to 231, which breaks once, and a drag toward 231 that stops after one
trusted frame. (b) Pen traces, left to right, of 109, the preimage $x^*$ at the end of the MDS drag,
and 231.}
\label{fig:scenario}
\end{figure*}

The nearest 9 in the data that is not among the ten neighbours of 109 is sample 231. On MDS the
path from 109 to 231 has no break (Figure~\ref{fig:overview}). The analyst drags from 109 to nine
tenths of the way toward 231; all 30 frames of the drag have a trusted preimage, but the preimage
$x^*$ has moved only 22\% of the way from 109 to 231 in the data. Drawn as a pen trace
(Figure~\ref{fig:scenario}b), it is still
a 4, with the third and fourth pen positions raised and the opening narrower. Close to a 9 on the
plane is not close to a 9 in the data: on MDS the position next to 231 stands for digits that are
still close to 4.

On PHATE the same path breaks once (Figure~\ref{fig:scenario}a), across $5.2\,\rnn$, and the drag toward 231 stops on a jump
after one trusted frame of 19, so PHATE gives no preimage next to 231 at all. MDS and PHATE thus
answer the analyst's question differently: on MDS the position next to 231 stands for a 4, on PHATE
for no data at all. The cross-method glyph of 109
shows that the embeddings also differ around the anchor: UMAP and t-SNE pull the ten neighbours in
(median placement ratio 0.73 and 0.72), MDS keeps them near their spacing in the data (1.45), and
LLE and PHATE push them out (2.29 and 3.45). Half of them lie inside PHATE's flow layer
(Figure~\ref{fig:flowlayers}), farther out than their place in the data neighbourhood predicts ($q=1.74$). $x_4$ has the largest loading share under
UMAP, t-SNE and LLE, $x_3$ under PHATE, while MDS spreads its response over $y_5$, $x_2$ and $x_4$;
which pen positions span the local layout of 109 also depends on the embedding.

\section{Case Studies}\label{sec:cases}

The first case, on single-cell data, asks what
surrounds a sample: what forms the boundary of a visually separated population. The second, on
clinical data, asks what lies between samples: what the positions between two states of a patient
stand for.

\subsection{LARRY: Are Visually Separated Progenitor Populations Distinct?}
LARRY~\cite{weinreb2020larry} is an in vitro lineage-tracing dataset of mouse haematopoietic
progenitors. We use 61 marker genes from the literature as features and the cell-type annotation
of the original study as classes. Clone barcodes do not
enter the embedding and serve as side evidence independent of expression. The
analyst's question is whether visually separated progenitor populations represent distinct
states in the data, or whether their boundaries come from the embedding.

\emph{Observation.} On UMAP (Figure~\ref{fig:teaser}a), the data form a main body and more than a dozen separate islands:
basophil and mast cell, monocyte, neutrophil, megakaryocyte and erythroid islands, and seven
islands made almost entirely of undifferentiated cells. A differential-expression query on each
of the last seven returns plausible names: Hlf, Procr, Meis1 and Flt3 are classic markers of
haematopoietic stem and multipotent progenitor cells, Dntt marks lymphoid priming, and Cx3cr1
marks monocyte and dendritic progenitors. An analyst would naturally read them as stem and
progenitor subtypes.

\emph{Geometric investigation.} The analyst clicks cell 272 on the Hlf island
(Figure~\ref{fig:teaser}b). Eight of its ten high-D neighbours lie outside the island,
26--38\,$\rnn$ away on UMAP, and none of the eight spokes arrives. The flow layer shows that the distance is not a stretch: toward the outside
neighbours it extends about 5.5\,$\rnn$ before it is truncated, with 35 truncated vertices, far
short of 26--38. For contrast, the analyst clicks cell 621 on the erythroid island
(Figure~\ref{fig:teaser}e,f), also separate from the main body on UMAP. Five of its high-D
neighbours lie outside the island, 9--16\,$\rnn$ away, and all five spokes arrive; the flow layer
extends about 10\,$\rnn$ toward them with 4 truncated vertices. Two islands that look alike on the
scatter plot are separated in different ways: one by a break of the map, one by a stretch of a
continuous neighbourhood.

\emph{Feature investigation.} At 272, Hlf has the largest loading, and in the median across the
whole island. On the PCP, 272 is raised on Hlf, Meis1 and Gata2 and sits at zero on the other
markers (Figure~\ref{fig:teaser}g); its neighbours on the island are raised on Hlf as well. At
621 the leading loadings are Car1, Gata1, Klf1 and Hbb-bs, a whole erythroid programme.

\emph{Cross-embedding investigation.} On PHATE and MDS (Figure~\ref{fig:teaser}c,d), the same eight
neighbours of 272 lie 3.6--18.5 and 2.4--14.2\,$\rnn$ away, all spokes arrive, and the flow layers
have no truncated vertex. The analyst repeats the spoke check on every island: eight cells per
island with the most high-D neighbours outside it, 144 anchors, each on all three maps. On UMAP,
spokes across the gap of the seven undifferentiated islands arrive in 0--42\% of cases, and in
none for the Hlf and Cx3cr1 islands; the same pairs arrive in 84--100\% on PHATE and 57--97\% on
MDS. Of the three maps, only UMAP breaks these neighbourhoods; PHATE and MDS keep most.

\begin{figure}[!t]
\centering
\includegraphics[width=0.85\columnwidth]{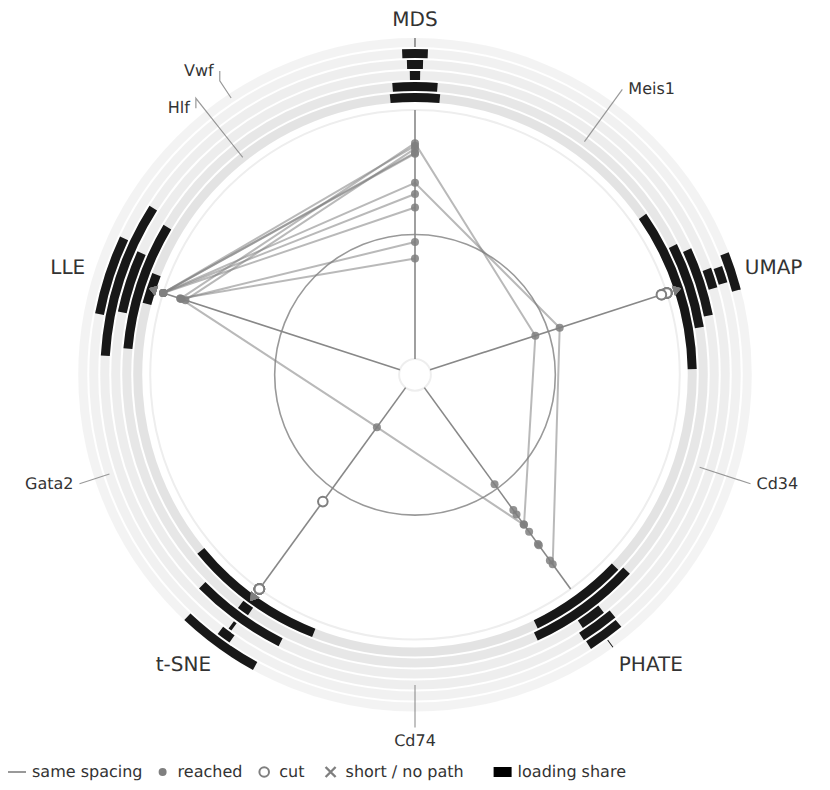}
\caption{Cross-method glyph of LARRY cell 272 on the Hlf island ($k=10$). Grey contours:
placement ratio of each neighbour under each method on a logarithmic scale, the circle marking the
same spacing as in the data; a hollow vertex marks a cut spoke. Black arcs: loading share of six
genes per method.}
\label{fig:radar_larry}
\end{figure}

The cross-method glyph of 272 adds t-SNE and LLE (Figure~\ref{fig:radar_larry}); its placement
ratios are measured in $k$-th-neighbour spacing relative to the data. On UMAP and
t-SNE the contours of the eight outside neighbours are interrupted on both sides of the axis: their
spokes are cut, and their placement ratios are 7.3--10.3 on UMAP and 10.0--13.9 on t-SNE; t-SNE
also cuts the spoke to one neighbour on the island. On MDS and PHATE all spokes arrive and the ten neighbours lie at ratios
0.7--4.6 and 0.9--4.8. LLE also reaches all ten, but places them far out (5.4--18.6): a stretch of
a continuous neighbourhood. The rings agree on the gene: Hlf has the largest
loading share under MDS, UMAP and t-SNE and the second largest under PHATE, after Meis1; only LLE
leads with other genes, Cd74 and Meis1.

\emph{Data-space verification.} Back in the data, each undifferentiated island is defined by one
gene: it is detected in all cells of the island (59\% for Dntt) and in 0--8\% of undifferentiated
cells in the main body, and 37--91\% of these detections are a single UMI. Island cells detect a
median of 3--4.5 of the 61 markers against 8 in the main body. After standardization, a single
UMI of a gene detected in 1--3\% of cells lies 6--7 standard deviations out and dominates the
distance; these cells therefore cluster in the data space as well, with 80--87\% of their high-D
neighbours on the same island. In 91--100\% of island cells, the clone also has cells outside the
island.

\emph{Interpretation.} Each of these stem-cell islands is a cluster formed where one rare marker
was detected; the data do group these cells, and UMAP and t-SNE cut the group off from neighbours
that PHATE, MDS and LLE keep connected. Whether the islands are distinct progenitor states remains a
biological question, but the analyst now knows what forms the boundary of each island and where
its distance on the plot comes from, which points the further investigation at the detection of
single markers rather than at new subtypes.

\subsection{PhysioNet 2012: What Lies Between Day One and Day Two?}
PhysioNet 2012~\cite{silva2012physionet} contains intensive-care records. Each patient
contributes two points, the first and the second 24 hours after admission, with 43 features such
as heart rate, temperature, the Glasgow Coma Scale (GCS), blood pressure, potassium and blood
urea nitrogen. The analyst first selects patients who were comatose on day one
(GCS$_{\min}\le8$) and awake on day two (GCS$_{\min}\ge13$): 124 patients, none of whom died.
Patient 598 is one of them. Between the two days, consciousness recovers, potassium falls and blood
pressure rises. On both PHATE and diffusion maps (DM), the two days lie some distance apart, and
the analyst asks what patient state the positions between them stand for.

\begin{figure*}[!t]
\centering
\includegraphics[width=\textwidth,height=0.85\textheight,keepaspectratio]{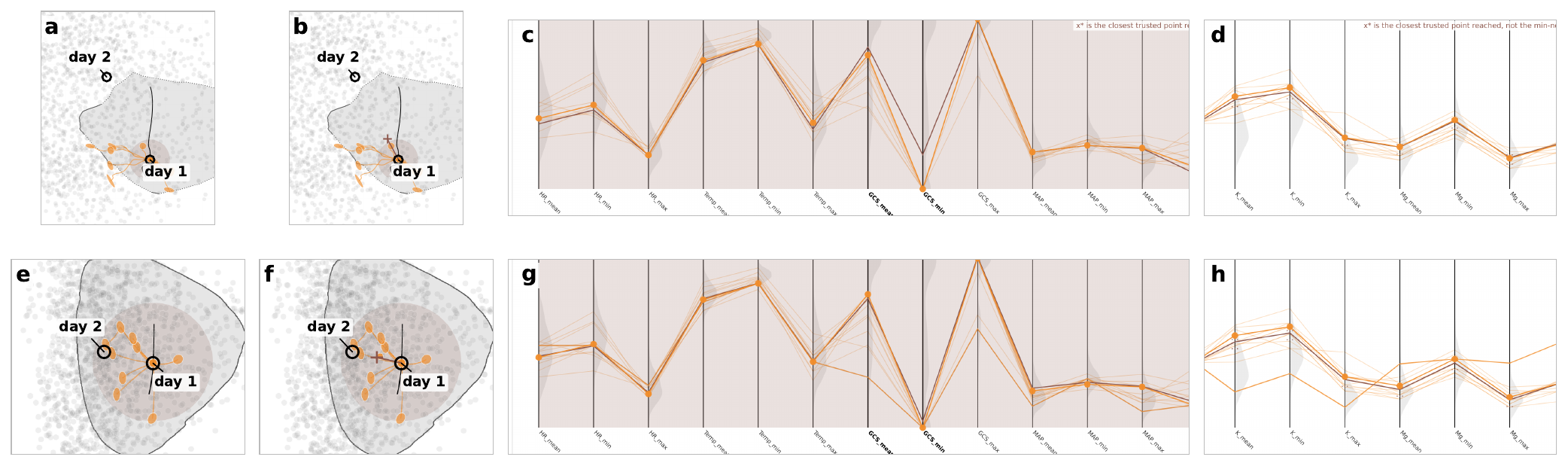}
\caption{Patient 598 on PHATE (a--d) and diffusion maps (e--h). (a, e) Day one as the anchor,
with its spokes, flow layer and the GCS loading curves; day two is circled. (b, f) The drag from day
one toward day two; the cross marks the position reached. (c, g) The PCP at that position, for heart
rate, temperature, GCS and mean arterial pressure, and (d, h) for potassium and magnesium. Day one is drawn in bold orange, its neighbours in light orange, the preimage $x^*$ in
brown with its band shaded, and the density of each feature in grey.}
\label{fig:physionet}
\end{figure*}

The analyst clicks day one and looks at the loading curves (Figure~\ref{fig:physionet}). On
PHATE, the GCS$_{\min}$ curve on its increasing side points almost straight at day two (cosine
$+0.89$); on DM the same curve points about 80\textdegree{} away (cosine $+0.21$). At day one, PHATE
places the direction of waking up on the side toward day two, and DM does not.

The analyst then drags from day one toward day two to a similar distance on both maps, about
8\,$\rnn$ on PHATE and 10\,$\rnn$ on DM, and reads the preimage on the PCP. On PHATE the preimage
is led by a rise in GCS: GCS$_{\min}$ changes most, and the three GCS columns take 64\% of the
change, so the change is led by a rise in consciousness. On DM, the preimage at the same position
barely moves GCS (14\%); potassium and magnesium fall instead, so the change is led by falling
potassium. Both
readings match part of what really happened to this patient. The two embeddings disagree on what the
distance between this patient's two days stands for: PHATE assigns it to the recovery of
consciousness, DM to the fall in potassium. The disagreement tells the analyst that, for this
patient, the meaning of that distance depends on the mapping, which the scatter plot does not
show.

\section{Geometric and Computational Evaluation}\label{sec:quant}
We ask three questions: what the readings mean on data whose geometry is known, how the maps of
common methods differ in regularity, and whether the constructions can be computed reliably and
cheaply.

\subsection{Data With Known Geometry}
We built four synthetic datasets of 600 points whose geometry is known, each aimed at one reading
(protocols and all numbers in Appendix~\ref{app:protocols}). On a sphere, which any planar map must
tear or fold, the intrinsic neighbours that t-SNE and UMAP place far apart carry the tear glyph and
a cut spoke in 8 of 9 and 5 of 6 pairs, while across a real gap between two squares all spokes
arrive. On a swiss roll, 14--15 of the 21 neighbours that are close only across the roll are flagged
as short circuits, with no false flag. On a plane of varying density, the area of the MDS flow layer
follows the density while radial consistency stays flat: extent and consistency are different
properties. On a sheet bent onto cylinders, $N$ of MDS rises monotonically with the bending, whereas
under t-SNE $N$ stays at the same level at every radius.

\subsection{Regularity of the Maps of Nine Methods}\label{sec:regions}
\begin{figure*}[!t]
\centering
\setlength{\tabcolsep}{0.5pt}
\renewcommand{\arraystretch}{0.4}
\begin{tabular}{@{}cccccccccc@{}}
 & {\scriptsize PCA} & {\scriptsize MDS} & {\scriptsize Diffusion maps} & {\scriptsize Lapl.\ eigenmaps} &
{\scriptsize PHATE} & {\scriptsize UMAP} & {\scriptsize LLE} & {\scriptsize Isomap} & {\scriptsize t-SNE}\\
\rotatebox{90}{\parbox{0.104\textwidth}{\centering\scriptsize iris 37}} &
\includegraphics[width=0.104\textwidth]{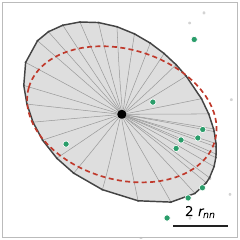} &
\includegraphics[width=0.104\textwidth]{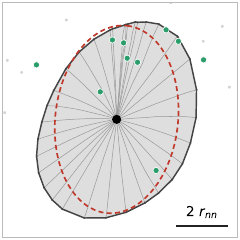} &
\includegraphics[width=0.104\textwidth]{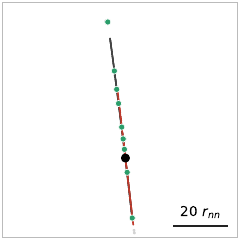} &
\includegraphics[width=0.104\textwidth]{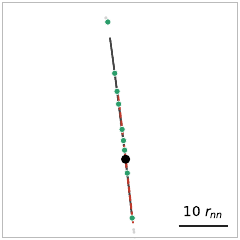} &
\includegraphics[width=0.104\textwidth]{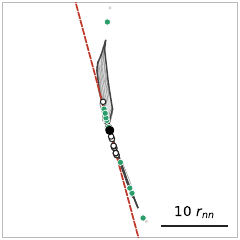} &
\includegraphics[width=0.104\textwidth]{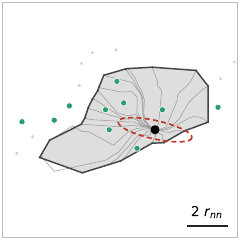} &
\includegraphics[width=0.104\textwidth]{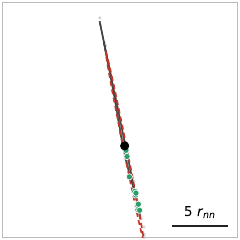} &
\includegraphics[width=0.104\textwidth]{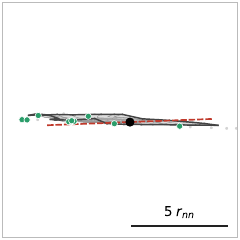} &
\includegraphics[width=0.104\textwidth]{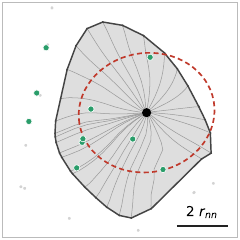}\\
\rotatebox{90}{\parbox{0.104\textwidth}{\centering\scriptsize glass 54}} &
\includegraphics[width=0.104\textwidth]{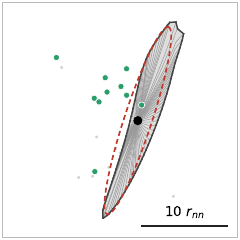} &
\includegraphics[width=0.104\textwidth]{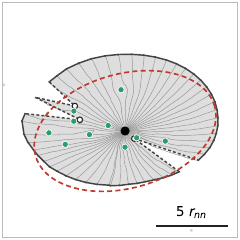} &
\includegraphics[width=0.104\textwidth]{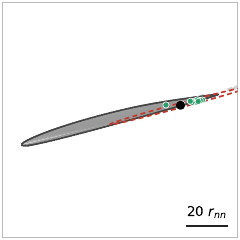} &
\includegraphics[width=0.104\textwidth]{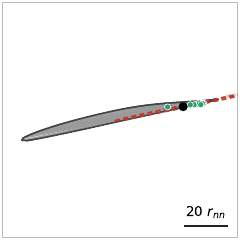} &
\includegraphics[width=0.104\textwidth]{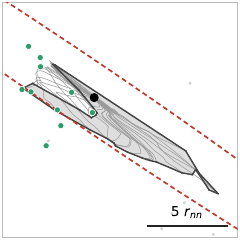} &
\includegraphics[width=0.104\textwidth]{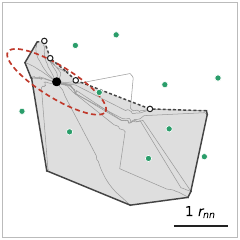} &
\includegraphics[width=0.104\textwidth]{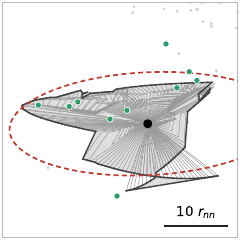} &
\includegraphics[width=0.104\textwidth]{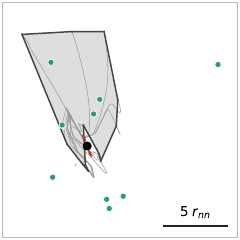} &
\includegraphics[width=0.104\textwidth]{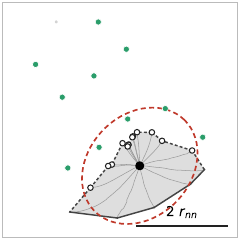}\\
\rotatebox{90}{\parbox{0.104\textwidth}{\centering\scriptsize breast cancer 147}} &
\includegraphics[width=0.104\textwidth]{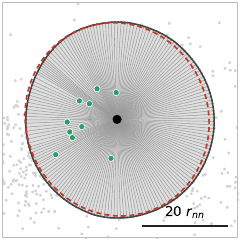} &
\includegraphics[width=0.104\textwidth]{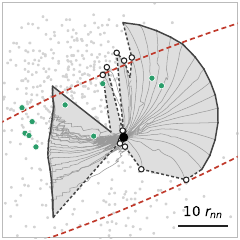} &
\includegraphics[width=0.104\textwidth]{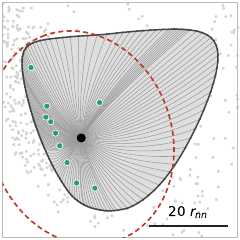} &
\includegraphics[width=0.104\textwidth]{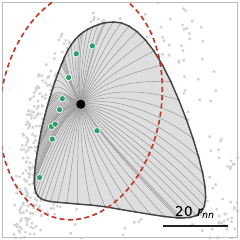} &
\includegraphics[width=0.104\textwidth]{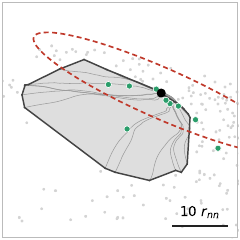} &
\includegraphics[width=0.104\textwidth]{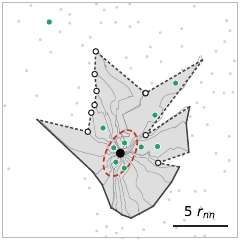} &
\includegraphics[width=0.104\textwidth]{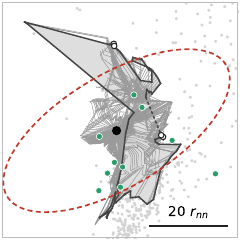} &
\includegraphics[width=0.104\textwidth]{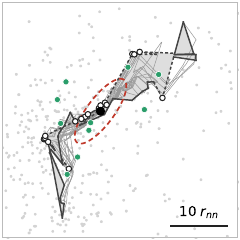} &
\includegraphics[width=0.104\textwidth]{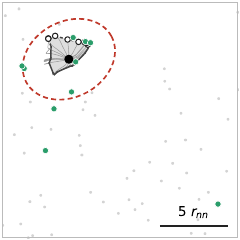}\\
\rotatebox{90}{\parbox{0.104\textwidth}{\centering\scriptsize banknote 350}} &
\includegraphics[width=0.104\textwidth]{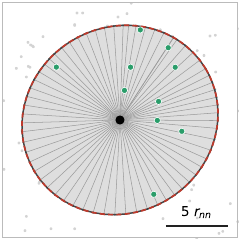} &
\includegraphics[width=0.104\textwidth]{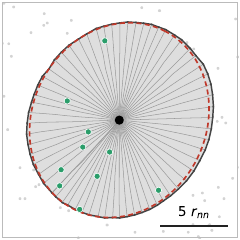} &
\includegraphics[width=0.104\textwidth]{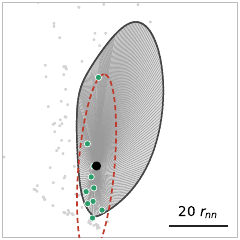} &
\includegraphics[width=0.104\textwidth]{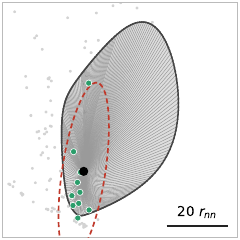} &
\includegraphics[width=0.104\textwidth]{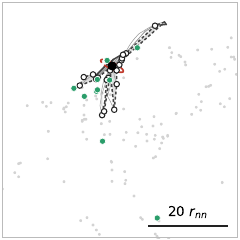} &
\includegraphics[width=0.104\textwidth]{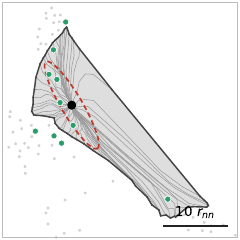} &
\includegraphics[width=0.104\textwidth]{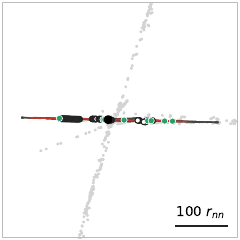} &
\includegraphics[width=0.104\textwidth]{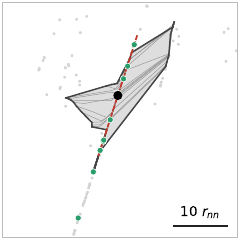} &
\includegraphics[width=0.104\textwidth]{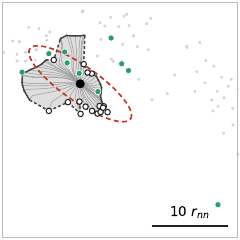}\\
\rotatebox{90}{\parbox{0.104\textwidth}{\centering\scriptsize yeast 378}} &
\includegraphics[width=0.104\textwidth]{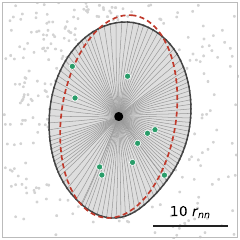} &
\includegraphics[width=0.104\textwidth]{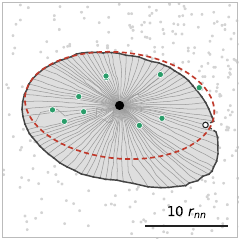} &
\includegraphics[width=0.104\textwidth]{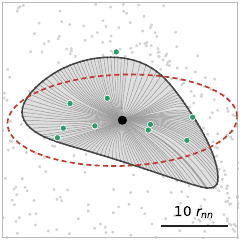} &
\includegraphics[width=0.104\textwidth]{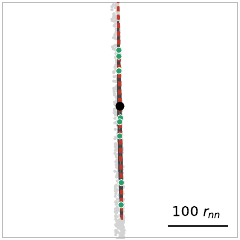} &
\includegraphics[width=0.104\textwidth]{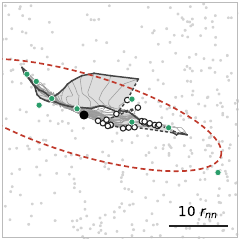} &
\includegraphics[width=0.104\textwidth]{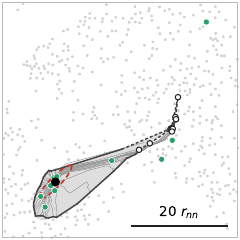} &
\includegraphics[width=0.104\textwidth]{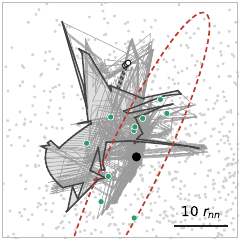} &
\includegraphics[width=0.104\textwidth]{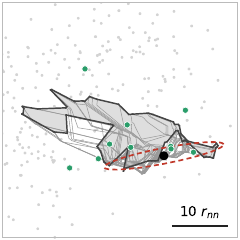} &
\includegraphics[width=0.104\textwidth]{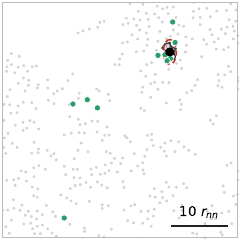}\\
\rotatebox{90}{\parbox{0.104\textwidth}{\centering\scriptsize MAGIC 520}} &
\includegraphics[width=0.104\textwidth]{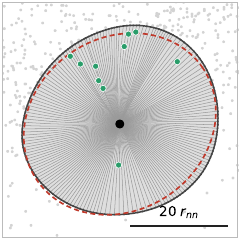} &
\includegraphics[width=0.104\textwidth]{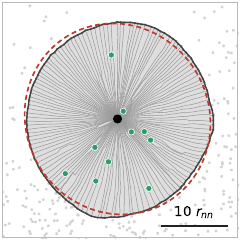} &
\includegraphics[width=0.104\textwidth]{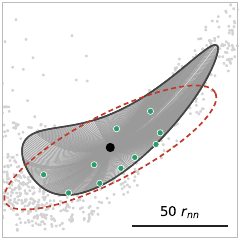} &
\includegraphics[width=0.104\textwidth]{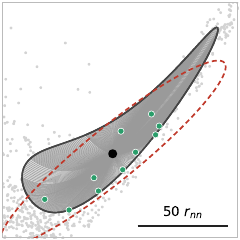} &
\includegraphics[width=0.104\textwidth]{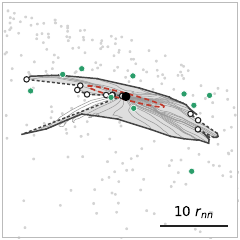} &
\includegraphics[width=0.104\textwidth]{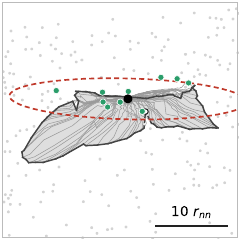} &
\includegraphics[width=0.104\textwidth]{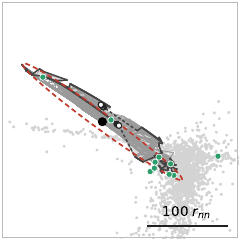} &
\includegraphics[width=0.104\textwidth]{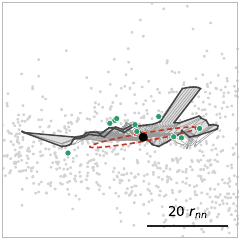} &
\includegraphics[width=0.104\textwidth]{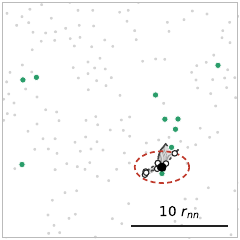}\\
\rotatebox{90}{\parbox{0.104\textwidth}{\centering\scriptsize pendigits 521}} &
\includegraphics[width=0.104\textwidth]{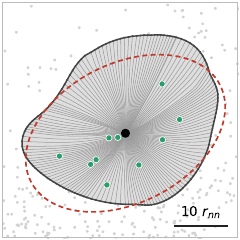} &
\includegraphics[width=0.104\textwidth]{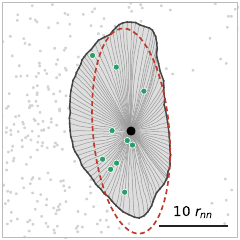} &
\includegraphics[width=0.104\textwidth]{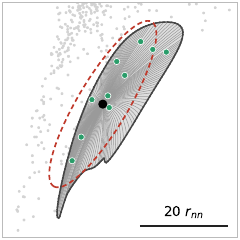} &
\includegraphics[width=0.104\textwidth]{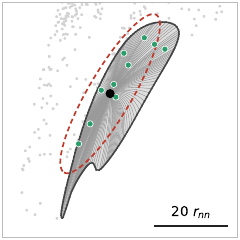} &
\includegraphics[width=0.104\textwidth]{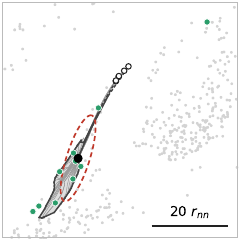} &
\includegraphics[width=0.104\textwidth]{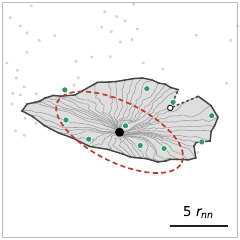} &
\includegraphics[width=0.104\textwidth]{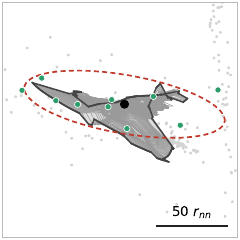} &
\includegraphics[width=0.104\textwidth]{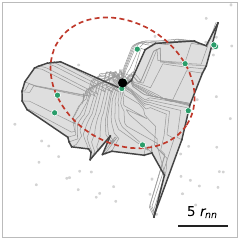} &
\includegraphics[width=0.104\textwidth]{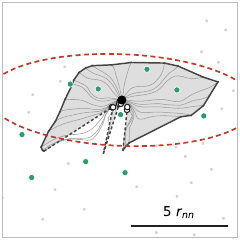}\\
\end{tabular}
\caption{One neighbourhood under nine embeddings. Each row is one anchor, the first random anchor of
its dataset that has a flow layer under every method; each panel is drawn separately and framed on
the flow layer (grey, with its rays) and the anchor's ten neighbours (green), with its own scale bar
in $\rnn$. Red dashed: the distortion ellipse at radius $r$; dashed edges and hollow ends: truncated
rays. Columns are ordered as in Table~\ref{tab:regions}.}
\label{fig:gallery}
\end{figure*}

We drew flow layers under the nine methods of Table~\ref{tab:methods} at 66 regions of seven
tabular datasets (Table~\ref{tab:regions}; Figure~\ref{fig:gallery} shows one region per dataset
under every method) and measured the linearization radius $\rho$ on fine walks from 27 of the
anchors (Appendix~\ref{app:protocols}). The maps fall into five classes of regularity.

\emph{Linear.} The map of PCA is linear, and the readings return exactly that: $N=0$, an area
equal to the first-order prediction, $\rho=1$. The map of MDS is nearly so:
on 73\% of the rays the prediction still holds at a quarter of the radius. For both, the
distortion ellipse describes the neighbourhood.

\emph{Smooth and curved.} The maps of Laplacian eigenmaps and diffusion maps give flat regions
(axis ratio 4--7) with $\rho\approx0.2$. The map of PHATE is smooth but strongly curved: the
deviation grows in proportion to the distance from the first step on, $\rho$ is 0.012, and in 39
of 66 regions the flow layer covers less than two thirds of the area its ellipse predicts.

\emph{Piecewise smooth.} The map of UMAP changes its form whenever the neighbour set of the
moving point switches. Within a piece $J$ is exact, but the first switch comes at 2.4\% of the
radius, and the jumps at the switches carry 38\% of the length of the image path. More than a
third of the change of the image is thus invisible to $J$: $\rho$ is 0.022, and the flow layer
exceeds its first-order prediction in 60 of 66 regions, by a median factor of 2.8. The map of LLE
has larger pieces: it follows its linear prediction to within 0.2\% at 5\% of the radius and
jumps at its first switch, at 11\%.

\emph{A corner at every sample.} Under Isomap, two rays that leave a sample in opposite
directions do not leave its image in opposite directions, even at 0.05\% of the radius. The map
is continuous but not differentiable at the samples, so $\rho$ lies below the first step of the walk and no ellipse describes
the neighbourhood at any scale.

\emph{Discontinuous within the neighbourhood.} The map of t-SNE is smooth near the sample
($\rho=0.13$), and its discontinuities~\cite{liu2025loomap} lie between the sample and its
neighbours: the flow layer of the median region contains a tenth of its neighbours, 26 regions
contain none, and 59 are truncated ($q=4.22$).

Regularity does not order the methods on one scale: UMAP has one of the smallest linearization
radii and still places its neighbours nearly in proportion to the flow layer ($q=1.28$), while t-SNE
is smooth near the sample and discontinuous beyond. Nor do the readings reduce to one another: of
the 213 regions with an axis ratio of at least 3, only 16 are nearly linear ($N<0.05$), and of the
154 nearly round ones, 36 have $N>0.3$. For the analyst, $\rho$ says how far to trust the
first-order glyphs of Section~\ref{sec:system}: over the neighbourhood under PCA and MDS, a
fraction of it under the spectral methods, LLE and t-SNE, a few percent under UMAP and PHATE, and
not at all under Isomap.

\begin{table}[!t]
\caption{Flow-Layer Readings, Median over 66 Regions: Radial Consistency $q$, Axis Ratio,
Convexity Deficit, Truncated Fraction, Nonlinearity $N$, Area Relative to the First-Order
Prediction, and Linearization Radius $\rho$\label{tab:regions}}
\centering
\footnotesize
\setlength{\tabcolsep}{3.5pt}
\begin{tabular}{|l|c|c|c|c|c|c|c|}
\hline
 & $q$ & axes & deficit & cut & $N$ & area & $\rho$\\
\hline
PCA & 1.02 & 1.3 & 0.00 & 0 & 0.00 & 1.00 & 1\\
MDS & 1.01 & 1.3 & 0.01 & 0.00 & 0.01 & 1.06 & $>0.25$\\
\hline
Diffusion maps & 1.18 & 4.3 & 0.00 & 0 & 0.16 & 1.01 & 0.21\\
Lapl.\ eigenmaps & 1.17 & 6.6 & 0.01 & 0 & 0.19 & 1.10 & 0.19\\
PHATE & 1.63 & 2.9 & 0.31 & 0.07 & 0.52 & 0.45 & 0.012\\
\hline
UMAP & 1.28 & 2.1 & 0.17 & 0.03 & 0.98 & 2.79 & 0.022\\
LLE & 1.41 & 4.1 & 0.46 & 0.00 & 0.40 & 0.49 & 0.16\\
\hline
Isomap & 1.59 & 2.6 & 0.37 & 0.00 & 1.27 & 2.26 & $<0.001$\\
\hline
t-SNE & 4.22 & 1.7 & 0.19 & 0.32 & 0.24 & 0.73 & 0.13\\
\hline
\end{tabular}
\end{table}

\subsection{Computational Accuracy and Cost}
We compared the loading curve, the reading that needs the most evaluations, with pointwise
re-solving of $y^*$ at each step of the same edit, on synthetic torus and sphere data (600 points,
five seeds, 30 anchors per seed), with feature edits of up to $\pm0.5\sigma$ (Table~\ref{tab:curve} in Appendix~\ref{app:protocols}).
The curve needs 42--60 times fewer objective evaluations than pointwise re-solving and runs
71--205 times faster in wall-clock time than refitting the embedding. Median endpoint differences
stay below $0.07\,\rnn$ for all three methods; for MDS they sit at the floor of the corrector.
On 1--13\% of arms the two end more than $1\,\rnn$ apart, on different branches of the map.

Flow layers were compared in the same way: at the 13 regions of Section~\ref{sec:regions} that
belong to the earlier anchors, under MDS, t-SNE, UMAP and PHATE, every ray vertex of the flow layer was also
re-solved pointwise; LLE evaluates its map pointwise by construction. The median difference per
region stays below $0.13\,\rnn$, branch disagreement is rare (0--1\% of the points in the median
region), and the readings change little (Appendix~\ref{app:protocols}).
Re-solving the same points takes 12--106 times more objective evaluations and 5--18 times more
wall-clock time.

\section{Discussion And Conclusion}\label{sec:limits}
\emph{From distortion to geometric understanding.} Distortion measures identify where an embedding 
departs from the data geometry. Reading embeddings as lenses complements these measures by revealing 
how such departures arise and what they mean in the data space. As the LARRY case illustrates, 
visually similar gaps can result from different geometric mechanisms. Beyond first order, the
flow layer adds readings that the ellipse does not determine, and the regularity of the map decides
how much of a neighbourhood the ellipse describes at all (Section~\ref{sec:regions}). These observations
motivate reading geometric properties together rather than reducing them to a single measure of embedding quality.

\emph{Embeddings as complementary lenses.} Rather than seeking a single embedding that best 
represents the data, analysts can read several embeddings as lenses and investigate what each 
reveals. Agreement across mappings lends support to an observation, while disagreement exposes its 
sensitivity to the mapping. The PhysioNet case illustrates how different embeddings emphasize different 
aspects of the same change in the data.

We have read embeddings as geometric lenses on high-dimensional data, showing how the space around and between the samples is rendered, and the flow layer
shows how a finite neighbourhood is rendered beyond its first-order approximation. Our evaluations and case
studies illustrate how complementary readings reveal structures and mapping effects that projected
sample positions alone do not show, and how comparing embeddings relates these observations to the
data. Read as a lens, an embedding shifts from a representation of where data points lie
to an instrument for investigating the geometry of the space in which they reside.

\section*{Acknowledgments}
The first author thanks Yuwen Long Esq. for her warm support and companionship throughout this work.

\bibliographystyle{IEEEtran}
\bibliography{refs}

\vspace{-2\baselineskip}%
\begin{IEEEbiographynophoto}{Xinyu Zhang}
earned his B.E. at Shandong University, Taishan College and Ph.D. at Stony Brook University. His research interests include multivariate data analysis, and reinforcement learning.
\end{IEEEbiographynophoto}
\vspace{-2\baselineskip}%
\begin{IEEEbiographynophoto}{Klaus Mueller}
is a Professor of Computer Science at Stony Brook University and a senior scientist at Brookhaven National Lab. His research interests include explainable AI, visual analytics, data science, and medical imaging.
To date, his 300+ papers have received over 16,000 citations.
He is an IEEE Fellow.
\end{IEEEbiographynophoto}

\clearpage
\appendices
\section{Proof of Proposition~1}\label{app:proof}
Write $A=J(x_i)U_iE_i$. Since $\gamma_\theta(s)-x_i=O(s)$ and $y^*$ is
differentiable at $x_i$,
$y^*(\gamma_\theta(s))-y_i=J(x_i)(\gamma_\theta(s)-x_i)+o(s)=s\,Au_\theta+o(s)$, uniformly in
$\theta$. Every point of $\frac1r(\mathcal{F}_i(r)-y_i)$ is therefore within $o(1)$ of the point
$A\,(s/r)u_\theta$ of $AB_1$, and every point $A\rho u_\theta$ of $AB_1$, $0\le\rho\le1$, is within
$o(1)$ of the image of $\gamma_\theta(\rho r)$; both one-sided distances vanish as $r\to0$. For the
second equality, $J(x_i)U_i$ has rank at most two, so its two leading right singular vectors $E_i$
span its row space and $J(x_i)U_iv=AE_i^\top v$ for every $v\in\mathbb{R}^d$; the orthogonal
projection $E_i^\top$ maps $B^d_1$ onto $B_1$.\hfill$\square$

\section{Methods and Implementation}\label{app:impl}
\emph{Data and fitting.} Data are deduplicated and standardized, and datasets with more than about
2000 samples are subsampled. Each embedding is fitted once with seed 0 and refined to a stationary
point of the objective used by the induced map, without which the fitted layout is not a minimizer
of that objective and $y^*(x_i)$ would not return the sample's own position; Table~\ref{tab:methods} gives the fit, the
induced map and the approximations per method. The ridge on $H_{yy}$ is $\lambda=10^{-3}$. The
anchors of the region comparison in Section~\ref{sec:regions} come from seven tabular datasets. Two
per dataset were selected in an earlier exploration, before the readings of
Section~\ref{sec:flowlayer} were fixed, and were kept unchanged: banknote (271, 597), breast cancer
(73, 311), glass (96, 117), iris (44, 65), MAGIC (109, 1881), pendigits (109, 1883) and yeast (184,
542). Eight more per dataset were drawn at random without replacement with one fixed seed. Iris 44
and three random anchors of iris and banknote have a tangent space of the full dimension and no flow layer. At pendigits 109, the
anchor of Fig.~\ref{fig:flowlayers}, $q$ is 0.89 under MDS and 1.74 under PHATE. For LARRY, the 61 marker genes are log-transformed,
standardized and clipped at $\pm10$, a common choice in marker-panel analysis, and whole clones are
subsampled to $N=1985$ cells. The anchors of the spoke check on each island are the eight cells with
the most high-D neighbours outside it; cells 272 and 621 rank first on their islands by this rule. Islands are the connected components of
the UMAP layout at a linking distance of $3\,\rnn$. Among the lineage islands, spokes across the gap
arrive on UMAP in 78--82\% of cases for the megakaryocyte/erythroid, erythroid and small mast cell
islands, in 37\% for the monocyte island and in 13\% for the large basophil/mast cell island.

\emph{PhysioNet.} Among the 124 selected patients, 519 and 598 have a distance between their two
days near the median under all nine methods and were selected on that criterion. For patient 519,
PHATE and DM both read a rise in GCS; patient 598 is the one on which they differ. The preimages
reported for 598 cover 1--11\% of the change between the two days in the data. On t-SNE, UMAP and
Isomap, no position between the two days has a trusted preimage.

\emph{Paths.} By default the map used for a path is built with both endpoints excluded from the
data, so that each endpoint is treated as an out-of-sample point rather than a sample the map was
fitted to; a path is therefore read with a slightly different map than the anchor's local
readings, and this choice biases paths toward breaks.

\emph{Unit of the placement ratio.} The $k$-th rather than the nearest neighbour sets the unit of
the placement ratio because distances concentrate in the data space, while ten neighbours placed
around a point on the plane necessarily spread over several nearest-neighbour spacings.

\emph{Cross-method glyph.} The axes are five methods in a fixed order, MDS, UMAP, PHATE, t-SNE and
LLE, with the current method added as a sixth axis when it is not among them; the order carries no
meaning. A contour only tracks its neighbour, and neither its shape nor its area is read. The
radial scale is logarithmic, with neighbours pushed away outside the baseline circle and pulled in
inside it, and values clipped to $[1/8,8]$. A short circuit or a neighbour without a graph path is
marked with a cross. The angular width of an arc is proportional to the loading share; the six
features with the largest share under any method are shown, ordered from the inside by their mean
share across methods. An axis whose anchor did not converge, or whose method has no induced map on
the data, carries no numbers. The glyph is computed in the background, one axis at a time, and each
axis is drawn as it arrives.

\emph{Inverse.} The preimage is continued by Gauss--Newton steps from the anchor. Following the
back-transport of Zhang and Mueller~\cite{zhang2026paperA}, which inverts the Jacobian restricted
to the tangent space of the data, every step is taken within the tangent space of the data
estimated at the current point, is the minimum-norm step in that space, and is capped at a
fraction of the mean distance to the nearest samples. At anchors where the estimated tangent space
has the full dimension of the data the constraint is empty, and the system offers no inverse there.
The preimage $x^*$ is one point among those the map sends to the position, the one reached by
least change from the anchor; the band gives the per-feature extent of the trusted preimages found
there. At the end of the MDS drag of Section~\ref{sec:scenario} the band is wide.

\begin{table*}[!t]
\caption{Fitting, Induced Map and Approximations per Method\label{tab:methods}}
\centering
\footnotesize
\begin{tabular}{|l|p{0.25\textwidth}|p{0.28\textwidth}|p{0.26\textwidth}|}
\hline
Method & Fit & Induced map & Approximation\\
\hline
MDS & metric SMACOF (scikit-learn), refined to a stationary point of the stress & stress of the
moving point against all other samples & distances smoothed by $\epsilon=10^{-8}$\\
t-SNE & Barnes--Hut t-SNE (scikit-learn), perplexity 30, refined to the exact KL divergence &
full KL divergence with only the moving point free, as in LOO-map~\cite{liu2025loomap} &
precisions fixed at their fitted values; the moving point uses the anchor's\\
UMAP & umap-learn, 15 neighbours, min\_dist 0.1, refined to the effective loss of Damrich and
Hamprecht~\cite{damrich2021umap} & effective-loss terms of the moving point, with its
memberships recalibrated at every $P$ & negative sampling replaced by its expectation; piecewise
smooth where the set of neighbours switches\\
PHATE & own implementation: 5 neighbours, decay 40, log potential, $t$ at the knee of the von
Neumann entropy, metric MDS on potential distances & stress of the moving point against
potential distances & only the moving point's transition row is recomputed; a smooth bandwidth
replaces the hard $k$-NN bandwidth\\
\hline
Isomap & scikit-learn, 5 neighbours & scikit-learn's out-of-sample transform & $J$ by central
differences; the transform has a corner at every sample\\
LLE & own implementation, 5 neighbours, regularization $10^{-3}$ & barycentre weights over the 5
nearest samples & $J$ by finite differences; jumps where the neighbours switch\\
PCA & scikit-learn & linear projection & none\\
\begin{tabular}[t]{@{}l@{}}Laplacian\\eigenmaps\end{tabular} & self-tuning Gaussian kernel, fuzzy union, eigenvectors of $D^{-1}W$ &
Nystr\"om extension & none for the extension; $J$ exact\\
Diffusion maps & same kernel, $\alpha=1$, $t=1$ & Nystr\"om extension & none for the extension;
$J$ exact\\
\hline
\end{tabular}
\end{table*}

\emph{Integration and truncation checks.} Implicit maps are integrated with periodic correction
back to the minimizer of the conditional objective. The branch check re-solves the minimizer from
the current position and fails when the solver does not converge, when the solution lies far from
the integrated position, or when $H_{yy}$ is not positive definite there. A step of an integrated path fires the jump check when it is longer than
five times the median of the path's previous steps. The step is then re-integrated in ten
sub-steps; if no sub-step exceeds a fifth of the original step, the step is a steep but continuous
stretch and passes, otherwise the path is truncated at a jump. Where the neighbour set that defines
the map switches within a step (the memberships of UMAP and the neighbours of the explicit
extensions), the step is not judged by the jump check: the new position is computed directly, for UMAP by
re-solving the minimizer from the previous position, and the path is truncated when this solve does
not converge or the position moves by at least 5\% of the diagonal of the embedding's bounding box. A smaller move of at least $1\,\rnn$
is drawn as a dashed segment.

\emph{Flow-layer outline and inverse search.} The outline of a flow layer is traced by the
endpoints of its rays, with extra rays where neighbouring endpoints diverge; its computation has a
time budget of $\max(10\,\mathrm{s},\,4\,\mathrm{s}\times N/100)$, larger for UMAP. A step of the
inverse continuation is capped at 0.3 times the mean distance from the current point to its 50
nearest samples. The inverse region is searched along an Archimedean spiral with a pitch of
$0.5\,\rnn$ around the anchor; after a failure the search resumes a quarter turn further, and it
stops at the third failure.

\emph{Software and hardware.} The back end uses Python 3.12, PyTorch 2.8, scikit-learn 1.9 and
umap-learn 0.5.12; PHATE, LLE and the spectral methods are our own implementations. The back end serves
readings through a REST interface, and the front end uses React 18.3 and D3 7.9. The system accepts
tabular data with up to 64 features. Timings were taken on a desktop CPU (AMD Ryzen 5 5600X, six cores, no
GPU) with six worker processes, on datasets of up to 2000 samples. An anchor takes under a
second; spokes and loading curves take 0.5--5\,s for MDS, t-SNE and UMAP and up to 16\,s for
PHATE; a flow layer takes 1--38\,s; a frame of a PCP drag takes 5--360\,ms. For the cross-method
glyph, fitting one method in the background takes 5--23\,s and 80--91\,s for PHATE, and one axis
of the glyph 0.1--17\,s, so that the five axes of an anchor take 15--28\,s (pendigits and LARRY,
three anchors each, $k=10$); with five embeddings held in memory, the machine used up to 8.8\,GB.

\emph{Figures.} Fig.~\ref{fig:flowlayers} is plotted from the rays of the back end, with the points of its
intermediate outlines re-solved to the minimizer; the other figures were captured in the live interface, zoomed per method to a similar number
of pixels per $\rnn$ and downscaled to a common scale; all numbers come from the same back-end
code.

\section{Protocols of the Numerical Checks}\label{app:protocols}
All checks ran on the machine of Appendix~\ref{app:impl}, with the readings computed by the system's
own back end called directly from Python.

\emph{Loading curves against pointwise re-solving.} The testbeds are a flat torus in
$\mathbb{R}^4$ and a sphere $S^2$, 600 points each, with seeds 25--29 and 30 anchors per testbed
and seed. A feature edit is $P(h)=x_i+h\,\sigma_f e_f$ with $h$ from $-0.5$ to $0.5$ in steps of
0.05. The loading curve walks each arm in ten steps, with a correction back to the minimizer every
five steps; values of $h$ after a jump truncation are dropped. The pointwise baseline solves
$y^*(P(h))$ independently at every $h$, with two restarts and a polish, starting from the anchor's
position. The refit baseline re-runs the embedding with the edited point and aligns it to the
original by a similarity Procrustes transform on the other points. Costs are counted as forward
evaluations of the objective; wall-clock times were taken per worker with one thread each, on
five parallel workers; the cost ratios are medians over anchors. Agreement is measured per arm by the endpoint
difference $\|\mathrm{curve}(\pm0.5)-\mathrm{pw}(\pm0.5)\|/\rnn$ on untruncated arms, and by the
maximum and root mean square of the difference over $h$; an arm whose endpoint difference exceeds
$1\,\rnn$ is counted as divergent, and the conditional objective is evaluated at both of its
endpoints. Confidence intervals are 95\% bootstrap intervals with 2000 resamples of whole anchors
within each seed. Refit timings ran on five parallel workers with contention. MDS and t-SNE use
the records of the original run; UMAP uses the system's
pipeline, in which the umap-learn layout ($n_\mathrm{neighbors}=15$) is refined to a stationary
point of the conditional objective before the induced map is read.

\begin{table}[!t]
\caption{Loading Curve vs.\ Pointwise Re-Solving: Median Endpoint and Maximum Difference in
$\rnn$ [95\% CI over Anchors], and Share of Arms Ending More Than $1\,\rnn$ Apart\label{tab:curve}}
\centering
\begin{tabular}{|l|c|c|c|}
\hline
 & endpoint & max over $h$ & divergent\\
\hline
torus / MDS & 0.066 [0.063, 0.070] & 0.18 & 2.2\%\\
sphere / MDS & 0.054 [0.050, 0.059] & 0.18 & 0.8\%\\
torus / t-SNE & 0.0053 [0.0052, 0.0054] & 0.011 & 3.2\%\\
sphere / t-SNE & 0.0081 [0.0075, 0.0088] & 0.11 & 10.9\%\\
torus / UMAP & 0.033 [0.031, 0.035] & 0.86 & 10.2\%\\
sphere / UMAP & 0.045 [0.042, 0.048] & 1.16 & 13.5\%\\
\hline
\end{tabular}
\end{table} The response to symmetric edits of
$\pm h$, the odd part of the curve, agrees with that of the pointwise map for MDS and t-SNE (median
relative difference 0.00--0.02 for $h\in\{0.1,0.25,0.5\}$) and for UMAP (0.015--0.02 at
$h=0.5$).

\emph{Flow layers against pointwise re-solving.} The regions of Section~\ref{sec:regions} at the 14
earlier anchors under MDS, t-SNE, UMAP and PHATE are computed with the system's own code path, one region at a time. For every
radial ray, each walked point up to the ray's final index after jump and branch truncation is
re-solved with the pointwise solver above, on the same conditional objective; a point counts as
branch disagreement when the two positions are more than $1\,\rnn$ apart, and the objective is
evaluated at both. The outline from the pointwise ray ends is compared with the flow layer by the
symmetric Hausdorff distance and the area ratio, and the readings are recomputed from it with the
same functions; $N$ is evaluated on the matched points. Seven PHATE, three MDS and one t-SNE region
stopped on the time budget of the system, as they would in use. Per method, the median difference per region is 0.003--0.06\,$\rnn$ for MDS, 0.002--0.04 for
t-SNE, below 0.02 for UMAP and 0.004--0.13 for PHATE. In the median region 0--1\% of the points end
more than $1\,\rnn$ apart, at most 19\% in one UMAP region, and there the pointwise solution mostly
has the lower objective. The outlines differ by a median Hausdorff distance of 0.15--0.46\,$\rnn$
across methods; per method, the median absolute difference of the readings is at most 0.04 in $q$,
0.06 in axis ratio, 0.02 in convexity deficit and 0.01 in $N$. Single regions differ more where
some ray ends diverge by several $\rnn$, most in two glass regions on t-SNE ($q$ changes by up to
1.9) and one on UMAP (axis ratio by 1.5).

\emph{Region comparison.} The 594 regions of Section~\ref{sec:regions} are computed with the
system's own code path, one region at a time, with every walked point of every ray recorded in the
data space and on the plane. The area column of Table~\ref{tab:regions} divides
the area of the flow layer by the area of the polygon through the linear predictions
$y_i+J(x_i)(P-x_i)$ of its ray ends, so that the bending of the rays along the data enters both;
it is 1.00 in every PCA region. Laplacian eigenmaps, diffusion maps and PCA are extended in closed
form and have no truncation by construction. The subdivision of the outline stopped on the time
budget of the system, as it would in use, in 44 PHATE regions, 19 each under MDS and Laplacian
eigenmaps, 12 under diffusion maps and at most 5 under each other method. The medians over the 53
regions at random anchors alone agree with Table~\ref{tab:regions}: $q$ is 4.45 under t-SNE, $N$
is 0.91 and the area ratio 2.57 under UMAP, and the area ratio is 0.58 under PHATE.

\emph{Radial consistency reading.} $q_j$ takes the direction of $y_j-y_i$ on the plane as the
image of the neighbour's direction in the principal response plane and extends the flow layer in
proportion along it. Neighbours flagged as short circuits are left out, and a region's reading is
the median over the others.

\emph{Nonlinearity reading.} $N$ is evaluated on all regions of the region comparison
(Section~\ref{sec:regions}). All
sampled points on valid rays enter the numerator and the denominator, which are averaged before
the ratio is taken. For Isomap and LLE, $J$ is the finite-difference derivative of the out-of-sample
extension.

\emph{Linearization radius.} From the first four random anchors of each dataset,
27 of which have a flow layer, we walk along the two principal directions of the flow layer,
in both senses, on the straight line $P(t)=x_i+t\,r\,v$ for $t$ up to 0.25 in 500 equal steps; the
image is continued from the previous step by the system's solver, or evaluated directly for the
explicit maps. This gives 108 rays per method. $\rho$ in Table~\ref{tab:regions} is the
median over rays of the first $t$ at which the deviation $\delta$ of Section~\ref{sec:flowlayer}
exceeds $\tau=0.1$; ``$>0.25$'' means that the median ray stays within the tolerance over the
walk. The PCA walk is continued to $t=1$ at the same step, and no ray leaves the tolerance. Under
Isomap the median ray exceeds it at the first step, $t=0.0005$. The median deviation at $t=0.05$ is 0 (PCA), 1.3\% (MDS), 2.5\% (diffusion maps), 2.7\%
(Laplacian eigenmaps), 0.2\% (LLE), 4.3\% (t-SNE), 33\% (PHATE) and 43\% (UMAP). For UMAP and LLE the set of neighbours that
enters the map is recorded at every step; a switch is a step at which it changes. Under UMAP the median ray has six
switches, the first at $t=0.024$, and the median step at a switch is 41 times the median of the
other steps; the largest step of the median ray is $0.13\,\rnn$, well below the $1\,\rnn$ from
which the system draws a break, so these jumps stay inside the flow layer. Under LLE the median ray has one switch, at $t=0.11$. For Isomap, the two rays that
leave an anchor in opposite senses give images $a$ and $b$ relative to $y_i$ with a median
$\|a+b\|/\|a-b\|$ of 1.64 at $t=0.0005$, where a differentiable map gives a value near zero (at
most 0.004 for the other methods).

\emph{Synthetic data with known structure.} Each set has 600 points, standardized as in the
system. Ground-truth geodesic distances are shortest paths on the symmetric 10-NN graph of the data
together with 8000 dense samples from the same distribution. (i) Two unit squares, the second
shifted by 1.5 and tilted, with a minimum distance of 0.65 between them; and a sphere. A
separated intrinsic neighbour pair is an intrinsic 8-NN edge whose length on the plane exceeds five
times the local median at both ends; this defines a pair that the map pulls far apart, not a tear
of the map. Ten anchors per set, five next to such a pair or the gap and five inside. (ii) A
swiss roll with $t\in[1.5\pi,6\pi]$ and height in $[0,20]$; a ground-truth short circuit is a
neighbour whose geodesic distance exceeds five times its Euclidean distance. Ten anchors, each with
at least one such neighbour. (iii) A plane $x=u^2$, with density proportional to $1/\sqrt{x}$,
tilted into $\mathbb{R}^3$; anchors in ten bins of $x$. (iv) A $\pi\times1$ rectangle bent onto
cylinders of radius $\infty$, 3, 1.5 and 1 and rotated isometrically into $\mathbb{R}^5$; six
anchors in the middle of each sheet. Sets (i)--(iv) have 6--10 anchors per condition; UMAP was run
on set (i) only.

The results, in the order of the sets, are:
\begin{itemize}
\item \emph{Separated intrinsic neighbours.} On a sphere, which any planar map must tear or fold,
we take the intrinsic neighbours that the map places far apart, more than five local median
spacings. Under t-SNE, 8 of these 9 pairs carry the tear glyph, the spoke reaches 1 of 9, and none
lies inside a flow layer, against 91\% of spokes reaching the other neighbours; under UMAP, 5 of 6.
Paths between these pairs either carry a break of 16--46\,$\rnn$ or end 14--58\,$\rnn$ away from
the target. Across a real gap between two squares, by contrast, no neighbour crosses and all
spokes arrive.
\item \emph{Short circuits.} On a three-turn swiss roll, 15 of the 21 neighbours that are close
only across the roll are flagged under MDS and 14 under t-SNE, with no false flag among the 79
other neighbours.
\item \emph{Sampling density and radial consistency.} On a plane whose density varies over a factor
of about ten, the MDS flow-layer area grows as samples thin out (Spearman $\rho=-0.89$ against
density) while radial consistency stays at one (1.000--1.004): the extent of a flow layer
and the consistency of the neighbours with it are different properties. Under t-SNE, radial
consistency stays above one (1.5--4.5).
\item \emph{Data bending and map nonlinearity.} On a rectangle bent onto cylinders of decreasing
radius, an extrinsic bending that leaves the sheet intrinsically flat, the median $N$ of MDS flow
layers rises monotonically, from $7\times10^{-6}$ (flat) to $0.012$ (half cylinder): MDS turns the
bending of the data into nonlinearity of the map. Under t-SNE, $N$ stays at 0.34--0.60 for every
radius: the method's own nonlinearity dominates, so a flow layer alone does not reveal the bending
of the data.
\end{itemize}

\end{document}